\documentclass{article}
\newif\ifauthorcopy
\authorcopytrue
\usepackage{microtype,graphicx,booktabs,array,tabularx,enumitem}
\usepackage{amsmath,amssymb,amsthm,mathtools}
\usepackage{tikz}
\usetikzlibrary{arrows.meta,calc}
\usepackage[hyperfootnotes=false]{hyperref}
\usepackage{needspace}
\ifauthorcopy
  \usepackage[preprint]{icml2027}
\else
  \usepackage{icml2027}
\fi
\newcommand{\contact}[1]{\mbox{\href{mailto:#1}{#1}}}
\hypersetup{pdftitle={Rate-Optimal All-Time Wasserstein Generation by Fixed ReLU Recurrences},hidelinks}
\icmltitlerunning{Rate-Optimal All-Time Wasserstein Generation by Fixed ReLU Recurrences}
\definecolor{ink}{HTML}{17334D}
\definecolor{teal}{HTML}{006C69}
\definecolor{ochre}{HTML}{A5491C}
\newtheorem{theorem}{Theorem}
\newtheorem{corollary}{Corollary}
\newtheorem{proposition}{Proposition}
\newtheorem{lemma}{Lemma}
\newcommand{\R}{\mathbb R}
\newcommand{\N}{\mathbb N}
\newcommand{\cP}{\mathcal P}
\newcommand{\cube}{[0,1]^k}
\newcommand{\unif}{\mu_*}
\newcommand{\law}[1]{(#1)_{\#}\unif}
\newcommand{\ind}{\mathbf 1}
\newcommand{\eps}{\varepsilon}
\newcommand{\Lip}{\operatorname{Lip}}
\newcommand{\pair}{\nu_{\pm}}
\newcommand{\norm}[1]{\lVert #1\rVert}
\newcommand{\code}[1]{\textsf{\textbf{#1}}}
\newcolumntype{Z}{>{\raggedright\arraybackslash}X}
\newcolumntype{L}[1]{>{\raggedright\arraybackslash}p{#1}}
\newcommand{\sect}[1]{Section~\ref{#1}}
\newcommand{\app}[1]{Appendix~\ref{#1}}
\newcommand{\thm}[1]{Theorem~\ref{#1}}
\newcommand{\prop}[1]{Proposition~\ref{#1}}
\newcommand{\lem}[1]{Lemma~\ref{#1}}
\ifauthorcopy\hypersetup{pdfsubject={Preprint}}\fi
\begin{document}
\twocolumn[
\icmltitle{Rate-Optimal All-Time Wasserstein Generation by Fixed ReLU Recurrences}
\ifauthorcopy
  \icmlsetsymbol{first}{*}
  \icmlsetsymbol{second}{\textdagger}
  \begin{icmlauthorlist}
    \icmlauthor{Lei Huang}{first,davis}
    \icmlauthor{Lingyou Pang}{first,hopkins}
    \icmlauthor{Tianyu Wang}{second,amazon}
    \icmlauthor{Jianyu Lin}{second,hopkins}
  \end{icmlauthorlist}
  \icmlaffiliation{davis}{Department of Statistics and Data Science, University of California, Davis}
  \icmlaffiliation{hopkins}{Department of Applied Mathematics and Statistics, Johns Hopkins University}
  \icmlaffiliation{amazon}{Amazon}
  \icmlcorrespondingauthor{The authors}{\contact{lllhuang@ucdavis.edu},
    \contact{lpang7@jh.edu}, \contact{timmwang@amazon.com}, \contact{jlin153@jh.edu}}
\else
\begin{icmlauthorlist}
\icmlauthor{Anonymous Authors}{anon}
\end{icmlauthorlist}
\icmlaffiliation{anon}{Anonymous Institution}
\icmlcorrespondingauthor{Anonymous Authors}{anon@example.com}
\fi
\icmlkeywords{generative models, Wasserstein approximation, recurrent networks, approximation theory}
\vskip 0.24in
]
\ifauthorcopy
\printAffiliationsAndNotice{%
  \raggedright
  \textsuperscript{*}Equal contribution and shared first authorship.
  \textsuperscript{\textdagger}Equal contribution and shared second authorship. }
\else
\printAffiliationsAndNotice{}
\fi
\begin{abstract}
We determine the worst-case Wasserstein error for a generator
that repeatedly applies one fixed ReLU layer to a state initialized
from a scalar uniform input. For any Borel law on $[0,1]^k$, a
single real bias programs a rational layer of width $4k+29$ to
attain $W_p$ error $O_{k,p}((1+t)^{-1/k})$ at every integer time
$t\ge0$ for all finite $p\ge1$. A matching lower bound holds for
the generated laws even if a fixed-width competitor chooses all
parameters and a common stopping time anew for each target and
budget. At a prescribed order $p$, the optimal worst-case growth
exponent of the input Lipschitz constant is $\max\{p,k-1\}/k$.
For one program serving all finite orders, a prescribed eventual
bound is attainable precisely when it outgrows every polynomial.
Through $T$ updates, the construction uses $O_k(T+1)$ bits per
register and $O_k(\log^2(2+T))$ fair bits.
\end{abstract}

\section{Introduction}\label{sec:intro}
Let $X$ be uniform on $[0,1]$ and consider the distribution that
assigns probability $1/2$ to each of two opposite vertices of
$[0,1]^k$. A continuous generator $f(X)$ with small error must
pass between the vertices. Suppose the first coordinate of $f$
crosses from $1/4$ to $3/4$ on an interval of length $\ell$,
staying between those levels. Every point in the interval maps
at least $1/4$ away from both atoms. The $W_p$ error is therefore
at least $\ell^{1/p}/4$. Shortening the crossing reduces this
lower bound but forces the slope to be at least $1/(2\ell)$.

We study this trade-off for a generator with a fixed number of
coordinates that repeatedly applies the same affine--ReLU layer.
It draws the input once. Its output must approximate the target
at every iteration, including the updates spent decoding
instructions and writing the next sample.

For a target law $\nu$ on $\cube$, write $\law{y_t}$ for the law of
the readout $y_t(X)$, where $\unif$ is the law of $X$. With the
$\ell_1$ ground metric, we obtain
\begin{equation}\label{eq:intro}
 W_p(\law{y_t},\nu)\le C_{k,p}(1+t)^{-1/k}.
\end{equation}
One choice of the parameters gives this bound at every integer
$t\ge0$ and for every $1\le p<\infty$. Only one initialization bias
depends on $\nu$. The constant may depend on $p$.

Specifying $p$ in advance leaves the optimal rate in
\eqref{eq:intro} unchanged. It does change how steep the map
$x\mapsto y_t(x)$ must be. At a prescribed order the sharp
worst-case bound has the form
\[
 \Lip(y_t)\le C'_{k,p}(1+t)^{\max\{p,k-1\}/k}.
\]
The term $p$ comes from crossing a gap, and $k-1$ from the
volume within a small distance of a curve. In three dimensions,
for example, the exponent is $2/3$ throughout
$1\le p\le2$ and $p/3$ thereafter. For simultaneous orders, even
the two vertices force faster growth than every power of $t$.
Conversely, any sequence of slope bounds growing faster than
every power suffices, even if it has large downward fluctuations.

\paragraph{Optimality for laws.}
An approximation bound for a transport map implies a bound for
its law by coupling on the same input. The reverse inference fails.
For example, $X$ and $1-X$ have identical laws although
$\mathbb E|2X-1|=1/2$. To prove a lower bound we count how many
separated laws a recurrence can approximate. Fix the width and
the source. For each budget $T$, some target forces $W_1$ error
of order at least $(1+T)^{-1/k}$, even if the generator chooses
all its parameters and one time $t\le T$ after seeing the target
and the budget. This time must be common to all inputs.

\paragraph{Relation to approximation results.}
At a single resolution, simultaneous finite-order accuracy follows
from feedforward approximation of discrete laws
\citep{yang,huang}. With fresh exact masses in successive layers,
one can also retain the last completed sample at every depth.
Combining a Hilbert curve with entropy bounds for monotone
functions gives an abstract $O(N)$-bit description at error
$O_{k,p}(N^{-1/k})$ \citep{li,gao}. The description alone
gives no bound on decoding time.
For recurrent function approximation, \citet{ahb} encode
instructions in a real parameter and retain completed iterates.
Composing a Hilbert curve with a scalar quantile gives a
transport. A suitable $L^p$ estimate for this transport implies
the rate at that order. In \app{app:alttransport} we also
construct a sparse interpolation program that attains
\eqref{eq:intro} simultaneously on a wider layer. The lower bound
for laws and the sharp input slope require separate arguments.
Table~\ref{tab:comparisons} in \app{app:compare} records the
assumptions in each case.

\paragraph{A construction from cell masses.}
Our recurrence works directly with the masses of dyadic cells.
At spatial resolution $h$ there are $N=h^{-k}$ cells, so the
recurrence has time for $O_k(N)$ operations. Allocating a growing
number of bits to every cell would exceed this budget. Equal
weights suffice through order $k$ \citep{li}, but rounding even
one mass to a multiple of $1/N$ can give error of order $N^{-1/p}$.
We pass each unassigned remainder to its parent cell and use a
finer mass unit there. The number of cells falls geometrically
as the precision increases, keeping both the number of bits and
the number of updates linear in $N$. To control the slope we
can change the precision and the order in which the same layer
visits the cells.

\section{Model and main results}\label{sec:model}
For a Borel map $f$ let $f_\#\mu$ denote the image of $\mu$ under
$f$, and write $\cP(K)$ for the Borel probability measures on $K$.
For laws $\alpha,\gamma$ on $\R^k$ with set of couplings
$\Pi(\alpha,\gamma)$, put
\[
   W_p(\alpha,\gamma)=
   \inf_{\pi\in\Pi(\alpha,\gamma)}
   \left\|\norm{x-y}_1\right\|_{L^p(\pi)},
\]
for $1\le p\le\infty$, allowing the value $+\infty$. At infinity
the norm is the essential supremum. The cube has diameter $k$.
Monotonicity of the norms for each coupling gives $W_p\ge W_1$.
For two maps on the same source space, coupling the outputs
through the input gives
\[
 W_p(f_\#\mu,g_\#\mu)\le
 \left\|\norm{f-g}_1\right\|_{L^p(\mu)}.
\]
We write $\N_0=\{0,1,\ldots\}$.

For integers $d,k,m\ge1$, input $x\in\R^d$, and parameters
$\theta=(U,a,W,b,V,c_0)$, define
\begin{equation}\label{eq:model}
 \begin{aligned}
 z_0(x)&=\rho(Ux+a),\\
 z_{t+1}(x)&=\rho(Wz_t(x)+b),\\
 y_{t;\theta}(x)&=Vz_t(x)+c_0 ,
 \end{aligned}
\end{equation}
where $\rho(v)=\max(v,0)$ acts coordinatewise and $U,W,V$
have sizes $m\times d,m\times m,k\times m$, respectively.
The input enters only through $z_0$, which already gives a
readout. An iteration evaluates the middle line once.
A \emph{trajectory} is the sequence of readout maps for one
fixed $\theta$. The recurrent bias $b$ is shared over time.
We call the additional restriction $a=b$ \emph{strict bias sharing}.
Unless specified otherwise, our upper bounds use $d=1$ and
$\unif=\mathrm{Unif}([0,1])$. We assume exact arithmetic.

\Needspace{19\baselineskip}
\subsection{Approximation at every iteration}
\begin{theorem}[One trajectory for all finite orders]\label{thm:upper}
For each \(k\) there are fixed rational \(U,W,b,V,c_0\) and a fixed rational
choice of all but one entry of \(a\) at width \(m=4k+29\), with the following
property. For every \(\nu\in\cP(\cube)\) one can choose the remaining entry
\(P_0\in[0,1]\) so that for every $1\le p<\infty$ and every $t\in\N_0$,
\begin{equation}\label{eq:upper}
 W_p(\law{y_t},\nu)\le C_{k,p}(1+t)^{-1/k}.
\end{equation}
The constants are independent of \(\nu\) and \(t\). All parameter entries
have absolute value at most \(289\). For every \(x\in[0,1]\) and every \(t\),
\(\norm{z_t(x)}_\infty\le16\) and \(y_t(x)\in\cube\).

With strict bias sharing, width \(4k+31\) suffices with the same bounds.
All matrices remain fixed and rational, and two entries of the shared bias
contain identical copies of \(P_0\). All other entries are fixed rational
numbers.
\end{theorem}

Zero padding gives the same bound at any larger width. For the
uniform law on $[-1,1]^d$ we take $X=(x_1+1)/2$ at initialization.
Appendix~\ref{app:strict} gives the bias compensation under strict
sharing. Section~\ref{sec:guide} describes the construction.

\subsection{The minimax error at a given budget}
To compare with a generator that knows its budget, fix $d,k,m$
and a Borel source $\mu\in\cP(\R^d)$ before choosing the target.
For $T\in\N_0$ let
\begin{equation}\label{eq:minimax}
\begin{aligned}
 E_p(\mu,T)&=\sup_{\nu\in\cP(\cube)}\inf_{\theta}
   \min_{0\le t\le T}W_p((y_{t;\theta})_\#\mu,\nu).
\end{aligned}
\end{equation}
The infimum allows unbounded real parameters chosen separately
for each target and budget. The generator repeats its chosen
layer and reads the output at one time for the entire source law.
Write $E_p^{=}$ for the same quantity under $a=b$.

\begin{theorem}[Worst-case error under a time budget]\label{thm:lower}
For fixed \(d,k,m\) there is \(c_{d,k,m}>0\) such that for every Borel
probability source \(\mu\) on \(\R^d\) and all $T\in\N_0$, $1\le p\le\infty$,
\begin{equation}\label{eq:lower}
\begin{aligned}
 E_p^{=}(\mu,T)\ge E_p(\mu,T)&\ge E_1(\mu,T)\\
 &\ge c_{d,k,m}(1+T)^{-1/k}.
\end{aligned}
\end{equation}
For the scalar uniform source, each fixed finite $p\ge1$ and
$m\ge4k+29$, we have
\[
 E_p(\unif,T)\asymp_{k,m,p}(1+T)^{-1/k}.
\]
The same equivalence holds for \(E_p^{=}\) when \(m\ge4k+31\).
\end{theorem}

The target in the lower bound can depend on $\mu$ and $T$.
It works for all orders. The proof in \sect{sec:count} allows
sources with atoms and imposes no moment assumption.

\Needspace{13\baselineskip}
\subsection{Input sensitivity}
For a map of the continuous seed we use the input Lipschitz
constant
\[
 \Lip(f)=\sup_{\substack{x,x'\in[0,1]\\x\ne x'}}
         \frac{\norm{f(x)-f(x')}_1}{|x-x'|}.
\]
Let $\pair=(\delta_{\mathbf0}+\delta_{\mathbf1})/2$ be the
two-vertex law of the introduction. Connectedness of the image
of $[0,1]$ \citep{tanielian} gives the following endpoint
calculation (\app{sec:limits}).

\begin{proposition}[Infinite order]\label{prop:endpoint}
For every \(m\ge1\) and \(T\ge0\),
\(E_\infty(\unif,T)=E_\infty^{=}(\unif,T)=k/2\).
For the target \(\pair\), no single trajectory satisfies
\eqref{eq:upper} with a constant bounded uniformly over finite \(p\).
\end{proposition}

At finite orders the length of the crossing interval gives
a lower bound on the required slope for this target.

\begin{proposition}[Sharp input sensitivity]\label{prop:lip}
For $\pair$, any trajectory satisfying \eqref{eq:upper} at every
finite order has $\Lip(y_t)/(1+t)^D\to\infty$ for every $D>0$.

Fix instead $1\le p<\infty$ and set $\lambda=\max\{p,k-1\}$.
For every target a program depending on $p$ achieves
\eqref{eq:upper} at this order with
\[
                 \Lip(y_t)\le C'_{k,p}(1+t)^{\lambda/k}.
\]
Both width options and all parameter and state bounds in
\thm{thm:upper} are retained. No smaller exponent suffices
uniformly over targets, even for arbitrary Lipschitz maps of
a scalar uniform seed chosen separately at each time.
\end{proposition}

The necessary growth condition in \prop{prop:lip} is sufficient
when the program may depend on the prescribed bound.

\begin{corollary}[Simultaneous orders]\label{cor:envelope}
Fix either implementation of \thm{thm:upper} and an eventually
positive real sequence $L_\bullet$. Then
$\log L_t/\log(2+t)\to\infty$ if and only if every
$\nu\in\cP(\cube)$ admits a single program $P_0(\nu,L_\bullet)$
giving \eqref{eq:upper} for all $t\in\N_0$ and all finite $p\ge1$
with constants $C_{k,p,L_\bullet}$, and $\Lip(y_t)\le L_t$ for
all $t\ge t_0(k,L_\bullet)$.
\end{corollary}

The constants and starting time are uniform over targets.
We know $L_\bullet$ offline and must bound the visible readout
at every sufficiently late time, even if the small values of
$L_t$ occur only sporadically (\sect{sec:costs}).

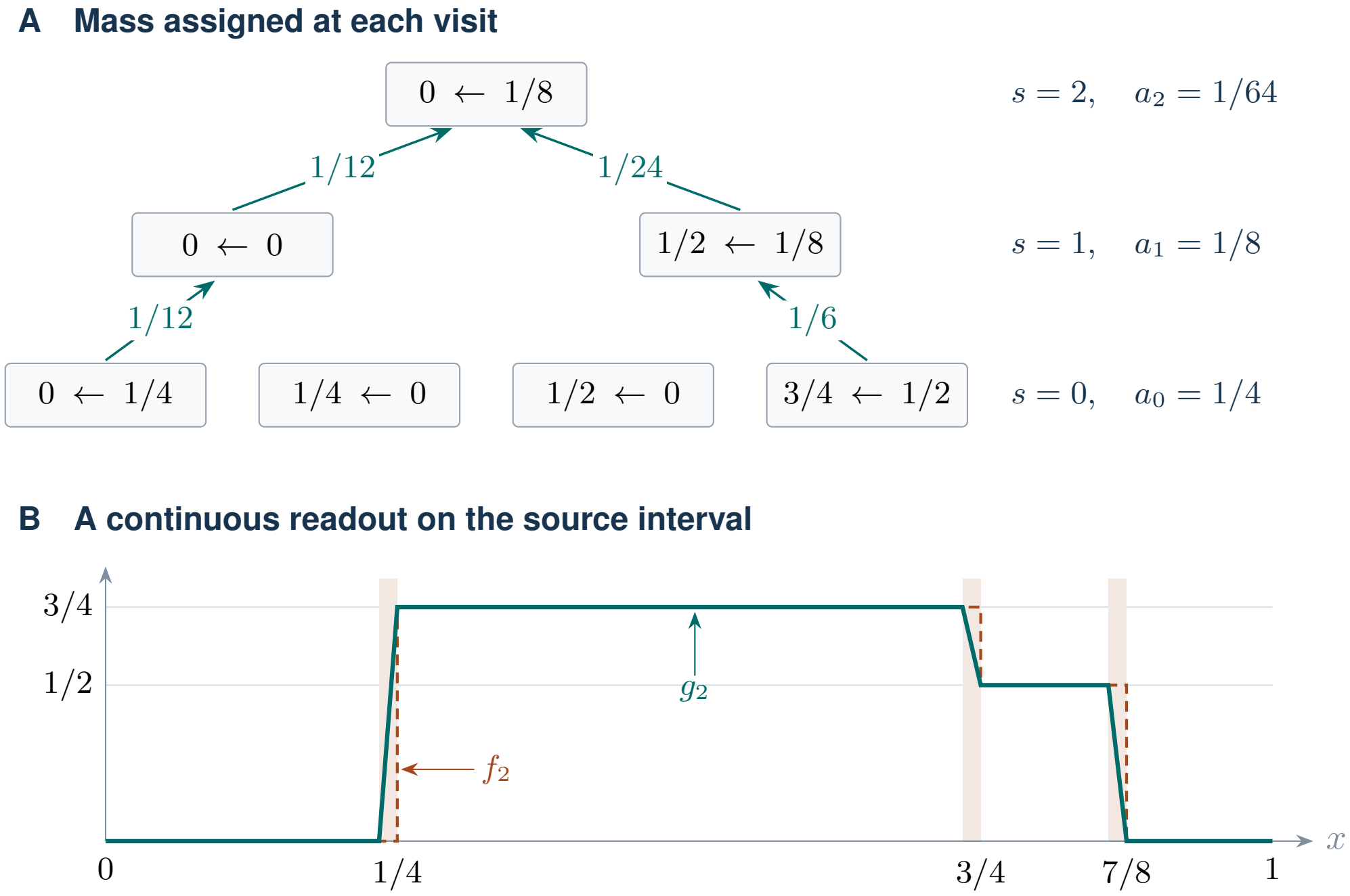
\begin{figure*}[t]
\centering
\begin{tikzpicture}[x=1cm,y=1cm,>=Stealth,
     cell/.style={draw=ink!45,fill=ink!3,rounded corners=1.5pt,
      minimum height=.62cm,minimum width=1.96cm,inner sep=2pt,font=\small},
     flow/.style={->,line width=.65pt,draw=teal},
     ann/.style={font=\footnotesize,fill=white,inner sep=1pt,text=teal}]
\node[anchor=west,font=\sffamily\small\bfseries,text=ink] at (0,3.93)
  {A\quad Mass assigned at each visit};
\foreach \x/\v/\w in {0.98/0/{1/4},3.46/{1/4}/0,5.94/{1/2}/0,8.42/{3/4}/{1/2}}{
  \node[cell] at (\x,.3) {\(\v\ \gets\ \w\)};
}
\node[cell] at (2.22,1.77) {\(0\ \gets\ 0\)};
\node[cell] at (7.18,1.77) {\(1/2\ \gets\ 1/8\)};
\node[cell] at (4.7,3.24) {\(0\ \gets\ 1/8\)};
\draw[flow] (.98,.64)--node[ann]{\(1/12\)} (2.05,1.42);
\draw[flow] (8.42,.64)--node[ann]{\(1/6\)} (7.35,1.42);
\draw[flow] (2.22,2.11)--node[ann]{\(1/12\)} (4.37,2.91);
\draw[flow] (7.18,2.11)--node[ann]{\(1/24\)} (5.03,2.91);
\foreach \y/\s/\a in {.3/0/4,1.77/1/8,3.24/2/64}
 \node[anchor=west,font=\small,text=ink] at (9.7,\y) {\(s=\s,\quad a_{\s}=1/\a\)};
\begin{scope}[shift={(.98,-4.06)},x=11.4cm,y=3.05cm]
\node[anchor=west,font=\sffamily\small\bfseries,text=ink] at (-.086,1.035)
  {B\quad A continuous readout on the source interval};
\foreach \y/\lab in {.5/{1/2},.75/{3/4}}{
 \draw[ink!15] (0,\y)--(1,\y);
 \node[left,font=\footnotesize] at (0,\y){\(\lab\)};
}
\foreach \x in {.25,.75,.875}{
 \fill[ochre!13] ({\x-1/64},0) rectangle (\x,.84);
}
\draw[ink!55,->] (0,0)--(1.035,0) node[right]{\(x\)};
\draw[ink!55,->] (0,0)--(0,.88);
\draw[ochre,thick,densely dashed] (0,0)--(.25,0)--(.25,.75)--(.75,.75)--(.75,.5)--(.875,.5)--(.875,0)--(1,0);
\draw[teal,very thick] (0,0)--({15/64},0)--(.25,.75)--({47/64},.75)--(.75,.5)--({55/64},.5)--(.875,0)--(1,0);
\foreach \x/\lab in {0/0,.25/{1/4},.75/{3/4},.875/{7/8},1/1}
 \node[below,font=\footnotesize] at (\x,-.013){\(\lab\)};
\node[font=\footnotesize,text=teal] at (.505,.48){\(g_2\)};
\draw[teal,->] (.505,.53)--(.505,.735);
\node[font=\footnotesize,text=ochre] at (.335,.23){\(f_2\)};
\draw[ochre,->] (.316,.23)--(.253,.23);
\end{scope}
\end{tikzpicture}
\caption{From $\tfrac13\delta_0+\tfrac23\delta_1$ to a continuous generator at resolution $h=1/4$. In A, \(v\gets w\) means mass \(w\)
is assigned at \(v\). Arrows carry positive remainders. In B, the staircase
\(f_2\) (dashed jumps) and its continuous version \(g_2\) (solid) differ only
in three shaded intervals of width \(1/64\). A run through several zero-mass
cells produces one transition.}
\label{fig:allocation}
\end{figure*}

\section{Generating a sample from cell masses}\label{sec:guide}
At stage $j\ge1$, partition the cube into $N=2^{kj}$ cells of
side $h=2^{-j}$. Assigning each cell's exact mass to its lower
corner costs at most $kh$ in every Wasserstein distance.
The difficulty is to describe the masses accurately enough for
large $p$ and still complete the stage in $O_k(N)$ updates.

Let $\nu=\tfrac13\delta_0+\tfrac23\delta_{e_1}$, with $e_1$
the first coordinate vector. Any equally weighted $N$-point
law $\eta_N$ assigns a multiple of $1/N$ to the open ball of
radius $1/2$ about zero. Since $3\nmid N$, this differs from
$1/3$ by at least $1/(3N)$. The discrepancy must travel a
distance of at least $1/2$. Thus
\[
 W_p(\nu,\eta_N)\ge\tfrac12(3N)^{-1/p}.
\]
For $p>k$ this eventually exceeds every fixed multiple of $h$.

More generally, weights in multiples of $2^{-\ell_j}$ amount
to a list of $2^{\ell_j}$ equal parts. The same calculation
requires $\ell_j\ge pj-O_p(1)$ for error $O_p(2^{-j})$.
For these two atoms, $\ell_j/j\to\infty$ is necessary and
sufficient for all finite orders, since rounding the weights
already proves sufficiency (\app{sec:mass}).

\subsection{Rounding the residual mass}
Use dyadic cells of side $h_s=2^s h$ for $s=0,\ldots,j$,
taking the right cell at boundaries except at $1$. Starting
with the leaves, let $b_Q$ denote the unassigned mass in $Q$.
Allocate $M_Q$ units at its lower corner, where
\[
 a_s=N^{-1}2^{-s^2},\qquad M_Q=\lfloor b_Q/a_s\rfloor.
\]
The residual submeasure passes to the parent at its original
locations. Each part moves just once, within its cell of final
assignment. The total mass and all allocations are multiples
of $a_j$, so the root assigns the entire remainder.

In Figure~\ref{fig:allocation} ($k=1$, $j=2$), the rightmost
leaf receives $2/3$, assigns $1/2$ at $3/4$ and passes $1/6$
to its parent. The parent assigns $1/8$ at $1/2$. Its remaining
$1/24$ and the other branch's $1/12$ give eight units of
$1/64$ at the root, recorded in four bits.

Every cell at level $s-1$ passes less than $a_{s-1}$ to its
parent. Hence the total mass reaching level $s\ge1$ is at most
$2^{-k(s-1)-(s-1)^2}$, and each displacement there is at most
$kh_s$. The resulting discrete law $\widehat\nu_j$ satisfies
\[
 \frac{W_p^p(\nu,\widehat\nu_j)}{(kh)^p}
 \le 1+\sum_{s\ge1}2^{ps-k(s-1)-(s-1)^2}.
\]
The first term bounds the contribution of the leaves. The
quadratic term in the exponent makes the series converge for
each finite $p$ with the same allocation.

Only the root uses units of $2^{-kj-j^2}$. Leaf counts sum
to at most $N$ and take at most $2N$ bits in unary with
delimiters. Each parent receives less than $2^k a_{s-1}$,
so $M_Q<2^{k+2s-1}$ (\lem{lem:mass}). The parents use
\[
 \sum_{s=1}^j N2^{-ks}(k+2s-1)\le(k+3)N \quad\text{bits}.
\]

\subsection{A continuous map of the seed}
Visit the lower corners in a serpentine walk, return to zero
along the same path and proceed to the next coarser grid.
Assign mass on the first forward visit to each cell.
Write $v_r,v_{r+1}$ for successive vertices and $c_r$ for the
cumulative mass just before leaving $v_r$. For input $x$, taking
each step with $c_r\le x$ gives a staircase $f_j$ with law
$\widehat\nu_j$.

Set $\eps=a_j$. Replace each step at $c_r$ by a linear ramp
ending at that threshold,
\[
 \alpha_r(x)=\rho(\eps-\rho(c_r-x))/\eps .
\]
The continuous map in Figure~\ref{fig:allocation}B is
\[
 g_j(x)=\sum_{r=0}^{R-1}\alpha_r(x)(v_{r+1}-v_r),
\]
where $R$ is the number of edges. For fixed $x$ the coefficients
are nonincreasing in $r$. After two steps, for example, the
weights on $v_0,v_1,v_2$ are $1-\alpha_0,\alpha_0-\alpha_1,
\alpha_1$, with $v_0=0$. The same telescoping identity makes
every partial sum a convex combination of vertices. Subtracting
a step therefore leaves all coordinates nonnegative, as required
by the ReLU update.

A threshold of zero gives weight one even at $x=0$.
A threshold of one uses the last $\eps$ of the input interval,
including for a return edge with no mass. Steps with a common
threshold combine into a single displacement. Each distinct
positive threshold requires a positive allocation, so there are
at most $2N$ such thresholds. Coupling $g_j$ and $f_j$ on the
same seed yields
\[
 W_p^p(\law{g_j},\widehat\nu_j)
 \le 2 k^p N\eps=2k^p 2^{-j^2}.
\]
Since $pj-j^2\le p^2/4$, this is $O_{k,p}(h^p)$. The triangle
inequality now gives $W_p(\law{g_j},\nu)=O_{k,p}(h)$. Distinct
thresholds are multiples of $\eps$, so at most one transition
has nonzero slope at a time. In particular
$\Lip(g_j)\le k/\eps$ (\lem{lem:path}).

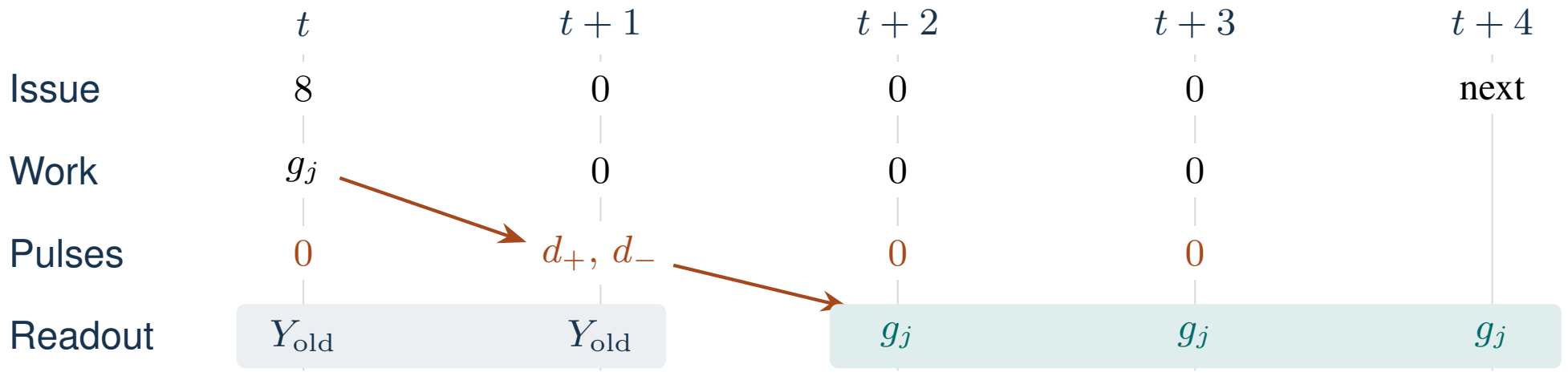
\begin{figure*}[t]
\centering
\begin{tikzpicture}[x=1cm,y=1cm,>=Stealth]
\foreach \p/\lab in {0/{t},1/{t+1},2/{t+2},3/{t+3},4/{t+4}}{
  \draw[ink!17] (2.55+2.45*\p,.14)--(2.55+2.45*\p,2.75);
  \node[font=\small,text=ink] at (2.55+2.45*\p,3) {\(\lab\)};
}
\foreach \y/\lab in {2.47/Issue,1.79/Work,1.11/Pulses,.43/Readout}
 \node[anchor=west,font=\small\sffamily,text=ink] at (0,\y) {\lab};
\foreach \x/\lab in {2.55/{8},5/{0},7.45/{0},9.9/{0},12.35/{\text{next}}}
 \node[fill=white,font=\small] at (\x,2.47) {\(\lab\)};
\foreach \x/\lab in {2.55/{g_j},5/{0},7.45/{0},9.9/{0}}
 \node[fill=white,font=\small] at (\x,1.79) {\(\lab\)};
\foreach \x/\lab in {2.55/{0},5/{d_+,\,d_-},7.45/{0},9.9/{0}}
 \node[fill=white,font=\small,text=ochre] at (\x,1.11) {\(\lab\)};
\draw[->,ochre,thick] (2.85,1.73)--(4.39,1.2);
\draw[->,ochre,thick] (5.6,1.01)--(7.05,.66);
\fill[ink!8,rounded corners=2pt] (2.0,.16) rectangle (5.54,.69);
\fill[teal!12,rounded corners=2pt] (6.89,.16) rectangle (12.92,.69);
\foreach \x in {2.55,5}\node[font=\small,text=ink] at (\x,.43) {\(Y_{\rm old}\)};
\foreach \x in {7.45,9.9,12.35}\node[font=\small,text=teal] at (\x,.43) {\(g_j\)};
\end{tikzpicture}
\caption{A release issued at \(t=b_j\). The difference pulses read the
aligned work vector before it is cleared. All output coordinates are written
on the same update, even if some values are unchanged. The next nonzero instruction can be issued at \(t+4\) or later.}
\label{fig:clock}
\end{figure*}

\subsection{The cost in layer updates}
The recurrence stores the partial path multiplied by $\eps/h_s$.
A step then adds or subtracts $\rho(\eps-\rho(c_r-X))$ in one
coordinate. Halving the work coordinates changes the scale to
that of the next coarser grid. At the root $h_j=1$, so
$D_j=kj+j^2$ doublings per coordinate recover the sample.
All intermediate values stay in the cube (\lem{lem:scale}).
This scaling avoids division at each edge and requires no
products of registers.

At threshold $c$ a register holds $1+X-c$. A second register
takes the value $H=\rho(1-(1+X-c))=\rho(c-X)$. The step size
$\beta$ for advancing $c$ first reaches $\eps$, setting the
running minimum for this stage. Returning to $a_0$ takes $j^2$
doublings. At a nonleaf cell the recurrence adds $M_Q a_s$ by
reading the digits from least to most significant. It advances
by $\beta$ on a one, doubles $\beta$ between digits and undoes
the doublings at the end. This takes at most three operations
per digit. Including moves, changes of scale and normalization,
the stage uses at most $(k^2+7k+21)N$ nonidle instructions.

The program register encodes symbols $s_i\in\{0,\ldots,8\}$ by
\[
 P_t=\sum_{i\ge0}2s_{t+i}17^{-i-1},\qquad
 17P_t=2s_t+P_{t+1}.
\]
Since $P_{t+1}\in[0,1]$, consecutive digit intervals have a
gap of length one. Pairs of ReLUs
extract the symbol exactly. Updating the threshold pairs from
the affine expression for the next tail saves a decoding step.
Seventeen coordinates decode the program and twelve store scalar
data and pulses. The remaining $4k$ store work, the two signs of
the difference from the old output, and the output itself.
The two additional coordinates under strict sharing compensate
for constant biases and cancel the repeated program bias
(\app{app:rows}).

\paragraph{Updating the joint law.}
Both $(X,X)$ and $(1-X,1-X)$ have the same law. Replacing one
coordinate first leaves the marginals unchanged but puts the
sample on the other diagonal. Its expected $\ell_1$ distance to
the original diagonal is $\mathbb E|2X-1|=1/2$. This is exactly
the $W_1$ error, by matching the unchanged coordinate.

To avoid partial replacements, the recurrence rotates its work
array into alignment and records both signs of the difference
from the old output while clearing the array. The next update
adds the signed difference to every output coordinate at once
(Figure~\ref{fig:clock}). Alignment takes at most $k-1$ idle
frames. Three idle symbols after each instruction suffice for
the updates and refreshes. Including the instruction itself,
the total is at most $k+3$ frames.

Let $\tau_j$ be the first frame displaying $g_j$. Summing the
geometric stage costs gives, for $\tau_j\le t<\tau_{j+1}$,
\[
 y_t=g_j,\qquad 1+t\le\tau_{j+1}\le B_k^*2^{k(j+1)}
\]
with $B_k^*$ as in \eqref{eq:clock}. Consequently
\[
 2^{-j}\le 2(B_k^*)^{1/k}(1+t)^{-1/k}
\]
for as long as $g_j$ is visible. Before $\tau_1$ the diameter
bound suffices.
This proves the rate in \thm{thm:upper}.
Appendices~\ref{sec:mass}--\ref{sec:execute} and
\ref{app:rows} give the full construction and timing.

\Needspace{22\baselineskip}
\subsection{Target information and random bits}
The real number $P_0$ may encode noncomputable information.
We assume the information needed to choose it is available
offline. A finite run distinguishes two costs, the description
of the target and the randomness used to sample from it.

\begin{proposition}[Finite horizons]\label{prop:prefix}
For either width in \thm{thm:upper} and any integer $T\ge1$,
a replacement program on the $17^{-T}$ grid or with
$b_T=\lceil T\log_2 17\rceil$ binary fractional bits preserves
all readout maps through $T$. With the binary version one may also
use a single seed of $D= kJ+J^2$ independent fair bits, where
$J=\lfloor(\log_2 T)/k\rfloor$. The resulting laws obey
\eqref{eq:upper} at every $0\le t\le T$ for every finite order.
Exact execution uses at most $\max\{b_T,D\}+T$ fractional bits
per register and $O_k(1)$ integer bits.

For any decoder whose only target information is a fixed-length $b$-bit
index and an optional common time $t\le T$, worst-case $W_1$
error at most $C(1+T)^{-1/k}$ requires $b=\Omega_{k,C}(T)$.
\end{proposition}

A program prefix preserves the maps on real inputs, whereas
discretizing the seed preserves the error rate. At time zero
neither requires any bits. For $T\ge1$ the first $T$ symbols
specify a closed interval of width $17^{-T}$ containing $P_0$.
Rounding the left endpoint up to the binary grid of
\prop{prop:prefix} stays inside the interval. All data updates
through $T$ agree, even if the terminal decoder states differ.

Round $X$ down using its first $D$ bits. Each stage released
by $T$ satisfies $2^{kj}\le T$, so its thresholds and ramp
endpoints are grid points. Off the original transition intervals
the rounded input gives the same staircase value. Their total
length is at most $2N\eps$. Halving adds at most one fractional
bit per update. The resulting word length grows with $T$, and
our time bound counts layer updates irrespective of bit cost.

Conversely a $b$-bit index and a choice of common time produce
at most $2^b(T+1)$ laws. For large $T$ the packing in
\sect{sec:count}, with $n=\lfloor(1+T)^{1/k}/(32(C+1))\rfloor$,
contains $2^{\Omega_{k,C}(T)}$ targets separated by more than
$2C(1+T)^{-1/k}$. A generated law can cover at most one of them
at the required accuracy (\app{sec:prefix}).

\paragraph{The cost of randomness.}
The explicit seed uses $O_k(\log^2(2+T))$ fair bits. More
generally, a cap $R(T)$ on the total number of independent fair
bits suffices for all finite orders precisely when
\[
 R(T)/\log(2+T)\to\infty .
\]
The program and constants may
depend on the sequence (\app{app:random}). For a prescribed $p$
the programs in \prop{prop:lip} use one discrete seed through
$T$ at the optimal rate. For rate constant $C$ the sharp
worst-case bit count (\app{app:fixedbits}) is
\[
 \max\{1,p/k\}\log_2(1+T)+O_{k,p,C}(1).
\]

\section{A lower bound for the generated laws}\label{sec:count}
Even a scalar input can produce a law with infinite support, so
counting output atoms would exclude much of the competing class.
We prove \thm{thm:lower} by separating a finite family of candidate
laws with a common list of tests. The order of the choices is
important. We first fix a generator for each target in a packing.
We can then choose one list that distinguishes all these generators.
For any fixed list we have an upper bound on the number of answer
strings over \emph{all} generators.

\subsection{From a packing to a common list of tests}
For an integer $n\ge1$ put $N=n^k$. Pair $2N$ grid centers at
mutual distances at least $1/(2n)$. A binary word selects one
center from each pair and assigns mass $1/N$ to each selection.
A greedy packing gives $2^{a_*N}\le L\le2^N$ words with pairwise
Hamming distance greater than $N/4$ for an absolute $a_*>0$
\citep{berger,private}. For any two selected laws, more than a
quarter of the mass of one lies on centers absent from the other.
Their $W_1$ distance therefore exceeds $1/(8n)$.

Suppose each of the $L$ laws can be approximated to within
strictly less than $1/(32n)$ in $W_1$. Choose a witness
$f_i=y_{t_i;\theta_i}$ for each law, with $t_i\le T$.
Clip each coordinate of $f_i$ to $[0,1]$ to obtain $g_i$.
Clipping in this argument can only reduce the error to a cube
target. The triangle inequality leaves the clipped laws more
than $1/(16n)$ apart. This lower bound applies in particular
to their coupling on the same input.

Independently draw $X\sim\mu$, a uniform coordinate $I$ and
a uniform threshold $U_*\in(0,1)$. Record the bit
$\ind_{\{f_i(X)_I>U_*\}}$, a subgraph test as in \citet{pollard}.
Clipping preserves the bit. Two clipped values $a\le b$ give
different answers precisely on $[a,b)\cap(0,1)$. Thus a test
distinguishes witnesses $i$ and $l$ with probability
\[
 \frac{1}{k}\int\|g_i-g_l\|_1\,d\mu>\frac{1}{16kn}.
\]
Only bounded quantities enter the integral. Neither atoms nor
the lack of a first moment of $\mu$ affects the argument.
With $M=32knN$ independent tests, a union bound gives
\[
 \Pr\{\text{some pair agrees on all tests}\}
 \le 2^{2N-1}e^{-2N}<1 .
\]
Hence one list distinguishes all the witnesses.

\subsection{The number of possible answer strings}
Fix this list. Put $q=T+1$. The number of real parameters,
\[
 P=md+m^2+2m+km+k,
\]
is independent of $T$. For one test at one time,
enumerate the masks of active ReLUs, including initialization.
A mask specifies at most $mq$ preactivations and the difference
between the tested output and its threshold. They are polynomials
in the same $P$ parameters. The degree starts at one and
increases by at most one per update and once for the readout.

Take the union of the polynomial lists for the individual tests
and times. There are at most
\[
 S=\max\{P+1,Mq(mq+1)2^{mq}\}
\]
polynomials of degree at most $q+1$. A single table of signs
recovers the active path for each test in sequence. A zero
preactivation takes the inactive branch, and equality to the
output threshold gives a zero bit. The bound of
\citet[Corollary~2.1]{gj} includes zero signs.

A time can be chosen separately for each witness. Once chosen,
it applies to the entire list. Thus one sign table produces at
most $q$ strings. Using $M\le32kN^2$ gives
\[
 \begin{aligned}
 a_*N&\le\log_2 L\le \log_2 q+P\log_2\frac{8e(q+1)S}{P}\\
 &\le C_{d,k,m}\big(q+\log_2(N+1)\big),
 \end{aligned}
\]
In particular the logarithm of the number of tests enters
additively with the time budget. With $n=\lceil(Aq)^{1/k}\rceil$
we have $N\ge Aq$, a contradiction for sufficiently large
fixed $A$. At least one target forces error at least $1/(32n)$
through time $T$. Monotonicity extends the result to all
orders. Appendix~\ref{sec:lower} gives the details and an
example showing why input-dependent stopping would invalidate
the count.

\Needspace{13\baselineskip}
\section{Sharp bounds on input sensitivity}\label{sec:costs}
The proof of \prop{prop:lip} involves two different thresholds
in $p$. For $k\ge2$ the two geometric lower bounds agree at
$p=k-1$. The construction changes at $p=k$. To see the source
of the difference, write $h=2^{-j}$ and $N=h^{-k}$ as in
\sect{sec:guide}, and consider the slope required for error
of order $h$.

\subsection{Crossing a gap and covering volume}
If $W_1(\law{f},\pair)<1/8$ for a continuous $f$, its first
coordinate takes a value below $1/4$ and another above $3/4$.
Between these values there is a crossing interval of length
$\ell$ throughout which the coordinate lies in $[1/4,3/4]$.
Every point of this interval maps at least $1/4$ away from
both atoms. For Lipschitz $f$ this gives
\[
 W_p(\law{f},\pair)\ge\tfrac14\ell^{1/p},\qquad
 \ell\Lip(f)\ge\tfrac12 .
\]
Eliminating $\ell$ and using \eqref{eq:upper} at sufficiently
late times yields
\[
 \Lip(y_t)\ge \tfrac12(4C_{k,p})^{-p}(1+t)^{p/k}.
\]
Given any $D>0$, choose a finite $p\ge1$ with $p>kD$ and
then let $t$ increase. The constant is fixed in this limit,
so the ratio to $(1+t)^D$ diverges.

For the uniform law on the cube the image must pass close to
a set of large volume. A curve of Lipschitz constant $L$ can be
covered by $1+O(L/r)$ balls of radius $r$. Doubling the radii
covers its $r$-neighborhood, of volume at most
\[
 C_k(1+L/r)r^k=C_k(r^k+Lr^{k-1}).
\]
If the error is $O(h)$, this
volume is at least $1/2$ for $r$ a sufficiently large multiple
of $h$. Hence $L\gtrsim h^{-(k-1)}$ at fine resolutions.
The crossing requires $L\gtrsim h^{-p}$, which dominates in
dimension one and for $p>k-1$ in higher dimensions. The
worst-case lower bound is therefore $h^{-\lambda}$ up to a
constant, where $\lambda=\max\{p,k-1\}$.

\subsection{A program for a prescribed order}
\paragraph{Orders up to the dimension.}
For $1\le p\le k$, represent the target as the law of $H(Q(X))$,
where $H$ is a $1/k$-H\"older Hilbert curve. To choose the
scalar quantile $Q$, lift $\nu$ to the interval by taking the
first preimage under $H$, and use the quantile of the lifted
law (\app{app:entropy}). Set the endpoint values of the transport to zero so
that the path closes. On an interior interval $I=[a,b]$ its
oscillation is at most $D_I=K_k(Q(b)-Q(a))^{1/k}$, where $K_k$
is the H\"older constant. Add $k$ to $D_I$ on intervals touching
an endpoint. The increments of $Q$ telescope, so
$\sum_I D_I^k=O_k(1)$. For any partition with at most $N$
pieces and any $a>0$, this implies
\[
 \sum_I D_I^a\le C_{k,a}N^{(1-a/k)_+}.
\]

Starting with $[0,1]$, bisect an interval only if the chords on
\emph{both} halves have slope at most $L=kh^{-\lambda}$.
Stop in any case at length $1/N$. The initial chord is constant,
so every retained chord respects the cap. On the shortest
intervals the integrated $p$th power of the error is at most
\[
 N^{-1}\sum_I D_I^p\le C_{k,p} N^{-p/k}=C_{k,p}h^p
\]
because $p\le k$.
At an earlier stop one of the child chords would violate the
cap, so $L|I|/2<D_I$. These intervals together contribute at most
\[
 \frac{2}{L}\sum_I D_I^{p+1}
 \le C_{k,p}h^{\lambda-(k-p-1)_+}=C_{k,p}h^p .
\]
The power $p+1$ in this sum accounts for the change of exponent
at $p=k-1$.

Round the polygon down to the spatial grid at the $N+1$ knots
$i/N$ and join consecutive rounded values. The extra error is
at most $kh$. The slope satisfies
\[
 \Lip(g_j)\le L+2khN\le 3L,
\]
since $\lambda\ge k-1$. Total variation is $O_k(Nh)$ by
\eqref{eq:chordcost}, so
$O_k(N)$ unit grid moves suffice. Advance the mass pointer by
$1/N$ for each chord, including a constant chord. With ramp width
$1/N$ all moves belonging to one chord share a threshold and sum
to precisely that segment. Choosing the polygon offline can
require information about the quantile beyond finite cell masses
(\app{app:low}).

\paragraph{Orders above the dimension.}
For $p>k$ the shortest-interval estimate no longer gives the
required power of $h$. We return to the residual masses of
\sect{sec:guide}. Choose the root unit $\eps=2^{-\lceil pj\rceil}$
so that $k/\eps$ is of order $h^{-p}$. The earlier estimate
$2k^pN\eps$ for the ramp error would then lose a factor $N$.

We change the order in which the recurrence visits the cells.
In a depth-first traversal, the visit to a node and the visits
to each child subtree form at most $1+2^k$ consecutive blocks.
Ignore empty blocks and combine moves with the same threshold.
A jump between successive occupied vertices crosses a block
boundary at their lowest common ancestor. Thus each level-$s$
node accounts for at most $2^k$ jumps of length at most $kh_s$.
Including the possible last return to zero, the combined jump
lengths $\ell_i$ satisfy
\[
 \sum_i\ell_i^p\le k^p+2^k k^p\sum_{s=1}^j n_s h_s^p
       =O_{k,p}(1),
\]
where $n_s=N2^{-ks}$. The ramps have disjoint interiors, so
\[
 \mathbb E\norm{g_j(X)-f_j(X)}_1^p
 \le\eps\sum_i\ell_i^p=O_{k,p}(h^p).
\]
At $p=k$ the sum
over levels would grow as $j$. The chord construction covers
this endpoint without a logarithmic factor.

It remains to control the rounding of the masses without
reducing $\eps$. Put $q=p-k$ and take $a_s=2^{-kj-d_s}$ with
\[
  d_s=\lceil qs+(q/2)\min\{s,j-s\}\rceil .
\]
The second term vanishes at the two ends. At intermediate
levels it makes the contributions to the transport bound
summable from either end. Indeed,
\[
 \sum_{s=0}^{j-1} 2^{qs-d_s}\le
 \sum_{s=0}^{j-1}2^{-(q/2)\min\{s,j-s\}}
 \le\frac{2}{1-2^{-q/2}}.
\]
The resulting transport error is $O_{k,p}(h)$
(\app{app:high}). The constant can grow as $p$ decreases to $k$.

On descent the recurrence doubles the work coordinates to match
the finer spatial scale. On return it reverses the spatial steps
at the new cumulative threshold before halving the coordinates.
Every partial work vector stays in the cube. Both constructions
take $\Theta_{k,p}(N)$ frames per stage on the original layer.
Consequently the stage slope bound $O_{k,p}(h^{-\lambda})$ gives
$O_{k,p}((1+t)^{\lambda/k})$ throughout the time the stage is
visible.

\subsection{One program for all finite orders}
The two vertices rule out a polynomial slope bound even along
a subsequence. Conversely, let $\log L_t/\log(2+t)\to\infty$.
An approximation may remain visible at a time when $L_t$ is
much smaller than at its release. The release time itself
depends on the target. We therefore choose the ramp width using
the smallest allowance over a whole tail of times.

Return to the grid walk of \sect{sec:guide} and take mass units
$2^{-kj-d_s}$, with $d_0=0$. At stage $j$ the ramp width is
$2^{-D_j}$ for $D_j=kj+d_j$. The transition cost in the $p$th
moment is at most $2k^p2^{-d_j}$ and the slope at most $k2^{D_j}$.
Since this stage can appear only at times $t\ge2^{kj}$, it
suffices for large $j$ to have
\[
   kj+d_j\le \inf_{t\ge2^{kj}}\log_2(L_t/k).
\]
The right side divided by $j$ tends to infinity. For $L_u>0$
write
\[
 R(u)=\max\{0,\lfloor\log_2(L_u/k)\rfloor\}
\]
and put $R(u)=0$ otherwise. For integer $s\ge1$ take
\[
 d_s=s\min\left\{s,\inf_{u\in\N,\,u\ge2^{ks}}
                  \left\lfloor\frac{R(u)}{2\log_2 u}\right\rfloor\right\}.
\]
The sets in the infima shrink as $s$ increases. Thus $d_s$ is
nondecreasing. We have $d_s/s\to\infty$, which controls every
fixed moment, and
$d_s\le s^2$, which keeps the total digit count linear even
when the precision jumps. At any sufficiently late time $t$
displaying stage $j$, the infimum includes $t$ itself. Since
$kj\le\log_2 t$ and eventually $R(t)\ge2\log_2 t$,
\[
 D_j\le\log_2 t+\frac{R(t)}{2k}\le R(t).
\]
This proves the eventual bound uniformly over targets
(\app{app:envelope}). The sequence need be neither monotone
nor computable. The readout need only stay below the cap.

For example, take $L_t=(2+t)^{\log\log(3+t)}$ at powers of
two and $L_t=\exp(t+1)$ elsewhere. Both logarithmic ratios
diverge, so one program per target suffices. Replacing the
exponent at powers of two by $3$ makes the bound impossible
for $\pair$. A single fixed order $p>3k$ already rules it out.

\paragraph{Scope.}
The slope controls the effect of changing the seed with the
program held fixed. Our time bounds count every layer update,
including those during which the readout is held constant.
Exact registers can require growing word length. Stability
under perturbations of the parameters and learning the program
from observations remain open.

\label{endbody}
\write-1{ENDMAIN page=\thepage}
\clearpage
\section*{Impact Statement}
The construction approximates a specified probability law.
If a synthetic dataset is generated from estimated masses that omit
a small population, high accuracy for that law can reproduce the
omission. Treating the rate as a guarantee of subgroup coverage
could conceal poor performance on that population during evaluation.
Coverage needs separate checks against the population of interest,
including checks of the precision used in deployment.

\section*{AI Disclosure Statement}
Generative AI assisted with mathematical constructions, proofs,
literature comparisons, writing, and the reorganization of the
main text and appendices. This included
finite-horizon guarantees, the fixed-order slope bounds, the
characterization of irregular slope limits in
Corollary~\ref{cor:envelope}, and the alternative interpolation
program. AI tools traced the timing and sign-count arguments,
checked selected references and developed and ran finite tests
of allocation, layer updates, prefix truncation, comparisons,
sign tables and precision schedules. AI also developed and ran
frame-by-frame tests of the wider interpolation program,
including exact piecewise affine comparisons, a clipping
example and fault injection (\app{app:frameaudit}).
The final mathematical statements, derivations, proofs, citations, code, and
reported computational results were independently reviewed and verified by the authors. No generative AI system is part of the proposed method or required to execute the recurrence or verification code.

\bibliographystyle{icml2027}
\bibliography{references}
\clearpage
\onecolumn
\appendix
\section{Allocating mass from fine to coarse scales}\label{sec:mass}
For \thm{thm:upper} we first approximate the target by a discrete law
with a short description. Appendix~\ref{sec:bridges} realizes this law
up to a controlled error by a continuous map with all partial sums in
$\cube$. Appendix~\ref{sec:execute} implements the sequence of these
maps on one recurrent layer.

At stage \(j\ge1\) the required error is \(O_{k,p}(2^{-j})\) in
\(O_k(2^{kj})\) steps. Equal weights alone can prevent this rate for
$p>k$, even with just two target atoms.

\begin{proposition}[A cost of equal weights]\label{prop:equal}
Write \(e_1\) for the first coordinate vector. For every \(N\ge1\) the law
\[
        \gamma_N=(2N)^{-1}\delta_0+(1-(2N)^{-1})\delta_{e_1}
\]
has \(W_p\)-distance at least \(\tfrac12(2N)^{-1/p}\) from every equally
weighted \(N\)-point measure, allowing repetitions, for \(1\le p<\infty\).
\end{proposition}
\begin{proof}
If the open ball of radius \(1/2\) about zero contains a point, it has
empirical mass at least \(1/N\). At least \(1/(2N)\) from that ball must
travel to \(e_1\). If it contains no point, all the mass sent to zero
travels at least \(1/2\). Either case gives the bound.
\end{proof}

The target in \prop{prop:equal} varies with $N$. For a fixed target
$\nu=\tfrac13\delta_0+\tfrac23\delta_{e_1}$ the same argument works
whenever $3\nmid N$. Write $m/N$ for the empirical mass of the open
half-radius ball. An excess over $1/3$ must travel from the ball to $e_1$,
and a deficit must arrive at zero from outside. Since $|3m-N|\ge1$,
the best equal-weight error lies between $\tfrac12(3N)^{-1/p}$ and
$(3N)^{-1/p}$, the latter by rounding $N/3$ to the nearest integer.
Dividing by $N^{-1/k}$ gives an unbounded ratio along $N=2^{kj}$
for every fixed finite $p>k$. When $3\mid N$ this law is represented
exactly.

\paragraph{Precision of the mass unit.}\label{par:dyadic}
For the fixed law $\nu=\tfrac13\delta_0+\tfrac23\delta_{e_1}$ and a
prescribed sequence of nonnegative integers $\ell_j$, the following
conditions are equivalent.
\begin{enumerate}
\item There are discrete laws $\eta_j$ with all weights in
$2^{-\ell_j}\N_0$ such that, for every fixed $1\le p<\infty$,
$W_p(\eta_j,\nu)\le C_p 2^{-j}$ for all $j\ge1$, for some $C_p>0$.
\item $\ell_j/j\to\infty$.
\end{enumerate}
Indeed, splitting each weight into equal parts realizes $\eta_j$ as
a uniform list of $2^{\ell_j}$ points with repetitions. The open-ball
argument above gives
\[
 \tfrac12 (3\cdot2^{\ell_j})^{-1/p}\le C_p2^{-j}
 \quad\Longrightarrow\quad
 \ell_j\ge pj-p\log_2(2C_p)-\log_2 3 .
\]
For each fixed $p$ the lower limit of $\ell_j/j$ is at least $p$.
Conversely, round $2^{\ell_j}/3$ to the nearest integer and assign
that many units at zero and the rest at $e_1$. This same choice for
all orders gives $W_p\le(3\cdot2^{\ell_j})^{-1/p}\le 2^{-j}$ once
$\ell_j\ge pj$. Finitely many earlier scales enter $C_p$.

This equivalence concerns dyadic weights at an intermediate discrete
stage for one law. The common denominator can be enormous even when
the list of distinct weights has a short description. The argument
imposes no lower bound on program length or on arbitrary generators
in \eqref{eq:model}. In particular, it does not force a specific
superlinear schedule.

\subsection{Residual submeasures}
Heuristically, the way around \prop{prop:equal} is to separate the resolution
where most mass is placed from the precision used for leftover slack. At the
finest level we allocate only multiples of \(1/N\); whatever fractional mass
remains is passed up to coarser parents, where the mass unit tightens fast
enough to overwhelm every finite moment \(p\), while the shrinking number of
coarse cells keeps the total bit count linear in \(N\).

Fix \(j\), write \(h=2^{-j}\) and \(N=2^{kj}\), and index dyadic grid levels
upward from the leaves. At level \(s\) set
\begin{equation}\label{eq:scales}
       h_s=2^s h,\qquad n_s=N2^{-ks},\qquad
       a_s=N^{-1}2^{-s^2},\qquad 0\le s\le j .
\end{equation}
There are \(n_s\) dyadic cubes of side \(h_s\), and \(a_s\) is the unit of
mass. The notation \(a_s\) in the allocation always refers to a scalar
quantum, separate from the initialization vector \(a\).
In each coordinate use left-closed, right-open intervals, including \(1\) in
the last interval. The partitions are nested and assign boundary atoms
unambiguously. Denote the lower corner of a cell \(Q\) by \(v_Q\).

At a leaf \(Q\) set \(\lambda_Q=\nu|_Q\). A nonleaf receives the sum of
the residual submeasures sent by its immediate children. Given this
incoming measure \(\lambda_Q\) at level \(s\), let
\begin{equation}\label{eq:round}
  b_Q=\lambda_Q(Q),\qquad
  M_Q=\lfloor b_Q/a_s\rfloor,\qquad w_Q=a_sM_Q .
\end{equation}
If \(b_Q>0\), we couple the submeasure \((w_Q/b_Q)\lambda_Q\) to the lower
corner \(v_Q\) and pass the residual submeasure \((1-w_Q/b_Q)\lambda_Q\) to the
parent cell; if \(b_Q=0\), both pieces vanish. An atom can therefore split
across several scales, while passing its unassigned submeasure upward preserves
its original position until that piece is finally placed.

The next lemma verifies that this upward cascade conserves total mass and hits
the desired balance: the quadratic decay of \(a_s\) beats every finite power
\(p\) in the transport sum, yet each nonleaf cell receives strictly less than
\(2^ka_{s-1}\) from its children and therefore needs only \(B_s=k+2s-1\)
binary digits to store \(M_Q\).

\begin{lemma}[Transport cost and integer lengths]\label{lem:mass}
The allocations sum to one. For \(\widehat\nu_j=\sum_Q w_Q\delta_{v_Q}\)
and every \(1\le p<\infty\),
\begin{equation}\label{eq:mass}
  W_p^p(\nu,\widehat\nu_j)\le (kh)^p A_{k,p},\qquad
  A_{k,p}=1+\sum_{s=1}^{\infty}2^{ps-k(s-1)-(s-1)^2}<\infty .
\end{equation}
The sum of the leaf counts is at most \(N\). At each other level the count
in each cell, including the root, fits in \(B_s=k+2s-1\) binary digits.
\end{lemma}
\begin{proof}
Every residual leaving a nonroot cell has mass strictly less than \(a_s\).
The root receives one minus all earlier allocations. Since \(1\) and all
earlier units are integer multiples of \(a_j\), its remainder vanishes.
This also proves that the assigned submeasures sum to \(\nu\) and define
a coupling with \(\widehat\nu_j\).

The leaf contribution to the \(p\)-th power of the cost is at most
\((kh)^p\). At level \(s\ge1\) the incoming mass is bounded by
\(n_{s-1}a_{s-1}=2^{-k(s-1)-(s-1)^2}\), and each assigned unit travels
at most \(kh_s\). Summing proves \eqref{eq:mass}. For every fixed finite
\(p\) the quadratic term in the exponent dominates the linear terms.

Each assignment of one leaf unit consumes \(1/N\) mass. At any nonleaf,
the \(2^k\) children together send strictly less than \(2^ka_{s-1}\), so
\begin{equation}\label{eq:bits}
                 0\le M_Q<2^k a_{s-1}/a_s=2^{k+2s-1}.
\end{equation}
The strict inequality ensures the claimed length even at the root.
\end{proof}

Because the leaf counts sum to at most \(N\), they can be encoded in unary with
one delimiter per cell; across all coarser levels combined, the total number of
binary digits (including leading zeros) satisfies
\[
     \sum_{s=1}^j n_s B_s
        \le N\sum_{s\ge1} 2^{-ks}(k+2s-1)\le(k+3)N ,
\]
where the last step uses \(2^{-ks}\le2^{-s}\). The finest mass unit
\(a_j\) is used at the root. At every nonleaf the code records the
number of units allocated there, irrespective of the precision of the
incoming mass.

\paragraph{An allocation with two atoms.}
For Figure~\ref{fig:allocation}A take \(k=1,\ j=2\) and
\(\nu=\tfrac13\delta_0+\tfrac23\delta_1\). The two nonempty leaves assign
\(1/4\) at \(0\) and \(1/2\) at \(3/4\), passing remainders \(1/12\) and
\(1/6\) to their parents. Only the right parent claims a unit \(1/8\) (at
\(1/2\)), sending \(1/24\) to the root. With \(1/12\) from the left branch the
root receives \(1/8\) and assigns it all at \(0\) as \(8\) units of size
\(1/64\). Its binary count is \(1000\). The two visits to the origin
contribute to the same discrete law.

\section{Continuous transitions along a grid path}\label{sec:bridges}
The staircase for \(\widehat\nu_j\) has the required law but can jump.
We replace the jumps by ramps. The recurrence in \app{sec:execute}
adds one displacement at a time and applies ReLU after each update.
A negative intermediate coordinate would be clipped and change the
subsequent path. We therefore control the entire sequence of partial
sums in \(\cube\), as well as the cost of smoothing.

\subsection{Ordering the visits}
For each level \(s=0,\ldots,j\), we form a closed walk that begins at the
origin, visits all \(n_s\) lower corners in serpentine order, and retraces the
same path back to the origin so that consecutive vertices always differ by a
single-coordinate step \(\pm h_s e_i\). In one dimension this is simply
increasing order; inductively in higher dimensions, we stack copies of the
lower-dimensional path across successive slices, alternating forward and reverse
traversals so each slice transition changes only the newest coordinate. Only the
first visit on the forward pass receives a cell's allocation (including the last
corner before turning back). Crucially, even a zero-weight level is traversed so
that the path geometry depends only on \(k\) and \(j\); at the root there is
only a single visit.

Concatenating these closed walks at the origin—merging consecutive origin visits
with no intervening edge—produces a vertex sequence
\(v_0=0,v_1,\ldots,v_R=0\) with \(R=2\sum_{s=0}^j(n_s-1)\) edges. For the edge
from \(v_r\) to \(v_{r+1}\), let \(c_r\) denote the cumulative mass assigned
through the visit to \(v_r\). These cumulative thresholds are nondecreasing, may
repeat across zero-mass visits or return edges, and are all integer multiples of
\begin{equation}\label{eq:eps}
       \eps=a_j=2^{-D_j},\qquad D_j=kj+j^2 .
\end{equation}
At a merged vertex, sum all allocations there before taking the outgoing
threshold. Mass at the final vertex counts toward the total even though
there is no edge leaving it.

\subsection{A ramp with its right endpoint at the threshold}
For \(x\in[0,1]\) define
\begin{align}
 L_r(x)&=\rho\big(\eps-\rho(c_r-x)\big),\qquad
 \alpha_r(x)=L_r(x)/\eps,\label{eq:ramp}\\
 g_j(x)&=\sum_{r=0}^{R-1}\alpha_r(x)(v_{r+1}-v_r).
 \label{eq:path}
\end{align}
Each ramp coefficient \(\alpha_r(x)\) rises linearly from zero to one across
\([c_r-\eps,c_r]\) and is constant outside that interval: a zero threshold
produces the constant one on \([0,1]\), while threshold one transitions on the
rightmost subinterval of width \(\eps\). For example, if \(k=j=1\)
and \(\nu=\delta_1\), the two thresholds are zero and one. The return
edge takes the map from \(1/2\) back to zero on \([3/4,1]\), even though
the final vertex receives no mass. Replacing every \(\alpha_r(x)\) by the
step function \(\ind_{\{x\ge c_r\}}\) yields a staircase \(f_j\) that, by
telescoping, equals the corner holding each interval's mass between successive
distinct thresholds; since finitely many endpoints carry zero measure,
\(\law{f_j}=\widehat\nu_j\) (illustrated in Figure~\ref{fig:allocation}B).

Using the common transition width \(\eps\) solves two problems at
once. First, because the thresholds are nondecreasing, the ramp weights are
nonincreasing in the edge index, so summation by parts turns every partial sum
into a convex combination of visited corners. Second, consecutive edges sharing
a threshold telescope into a single transition, while distinct positive
thresholds are separated by at least \(\eps\) and number at most \(\sum_s n_s\le2N\). Separation controls the maximum
slope, and the count controls the total length of the transition intervals.

\begin{lemma}[All path prefixes]\label{lem:path}
Every partial sum in \eqref{eq:path} lies in \(\cube\), pointwise on
\([0,1]\). The final map is continuous, has \(\Lip(g_j)\le k/\eps\),
and satisfies for all finite \(p\ge1\)
\begin{equation}\label{eq:stage}
 W_p(\law{g_j},\nu)\le F_{k,p}h,\qquad
 F_{k,p}=k\big(A_{k,p}^{1/p}+2^{1/p+p/4}\big).
\end{equation}
\end{lemma}
\begin{proof}
For fixed \(x\), \(1\ge\alpha_0\ge\cdots\ge\alpha_{R-1}\ge0\).
For any \(1\le l\le R\) summation by parts gives
\begin{equation}\label{eq:convex}
 \sum_{r=0}^{l-1}\alpha_r(v_{r+1}-v_r)
  =(1-\alpha_0)v_0+
    \sum_{r=1}^{l-1}(\alpha_{r-1}-\alpha_r)v_r+\alpha_{l-1}v_l .
\end{equation}
This is a convex combination, and the empty sum is zero. Thus reversing
direction or crossing a zero-weight level cannot drive a partial coordinate
below zero. The edges with a given threshold form a consecutive group. Their
net displacement is the difference of the two extreme vertices in traversal
order, of norm at most \(k\). Distinct thresholds are separated by at least
\(\eps\). At most one group changes on each open linearity interval, so the
continuous piecewise affine sum has the stated Lipschitz bound.

Each distinct positive threshold requires a positive allocation. There are
at most \(\sum_s n_s\le2N\) such allocations, even though the path also
contains the return trips. Couple \(g_j(X)\) and \(f_j(X)\) using the same
\(X\). They can differ only on the union of the transition intervals, where
the distance is at most \(k\). Hence
\begin{align}
 W_p^p(\law{g_j},\widehat\nu_j)
  &\le 2k^pN\eps=2k^p2^{-j^2}
  \le (kh)^p\,2^{1+p^2/4}.\label{eq:transition}
\end{align}
The last inequality uses \(-j^2+pj\le p^2/4\).
Apply the triangle inequality and \lem{lem:mass}.
\end{proof}

\section{Execution by one recurrent layer}\label{sec:execute}
We implement all stages \(j\ge1\) by the single affine--ReLU update
in \eqref{eq:model}. First we give the logical instructions and bound
their registers independently of the physical realization
(Appendix~\ref{sec:program}). We then verify the frame-by-frame
updates in Appendices~\ref{sec:frames} and~\ref{app:rows}. This order
lets us check when ReLU acts as the identity. The schedule depends on
\(\nu\) and \(k\) alone and is common to all input values \(X\).

\subsection{Instructions and registers}
To evaluate \eqref{eq:ramp} without multiplying state variables,
we represent the cumulative mass \(c\) by \(S=1+X-c\). The step size
\(\beta\) and its running minimum \(E\) start at one. At each refresh
\(H=\rho(1-S)=\rho(c-X)\) measures how far the pointer lies ahead of
\(X\). Once \(E=\eps\), the layer forms
\(L=\rho(E-H)\), which is precisely the unnormalized ramp in \eqref{eq:ramp}.
Alongside these scalars, the machine maintains a logical work vector \(w\) and a
visible output \(Y\), both initially zero. Table~\ref{tab:instructions} lists
the nine-symbol alphabet; coordinate indices for vector instructions are
determined purely by their issue time.

\begin{table}[htbp]
\centering\small
\caption{The alphabet. An instruction at frame \(t\) uses the old state.
An idle symbol lets earlier operations finish. The stated completion times
include the one-frame pulse used for each data update.}
\label{tab:instructions}
\begin{tabularx}{\linewidth}{@{}lZL{.32\linewidth}@{}}
\toprule
Symbol & Logical operation & When the change is available\\
\midrule
\code{0} & Issue nothing. Rotation and refresh continue. & No new pulse\\
\code{1}, \code{2} & Add \(L\) to \(w_i\) or subtract it. & \(t+2\)\\
\code{3} & Advance \(c\) by \(\beta\), subtracting \(\beta\) from \(S\). &
 \(S\) at \(t+2\), \(H\) at \(t+3\)\\
\code{4}, \code{5} & Halve or double \(\beta\). &
 \(\beta\) at \(t+2\), \(E\) at \(t+3\)\\
\code{6}, \code{7} & Halve or double \(w_i\). & \(t+2\)\\
\code{8} & Capture \(w\), clear the work vector, add one to \(S\)
 and replace \(Y\) by the captured vector. &
 Reset at \(t+1\), all of \(Y\) at \(t+2\)\\
\bottomrule
\end{tabularx}
\end{table}

\subsection{The stage program}\label{sec:program}
A rescaling invariant lets one fixed layer traverse all scales in
\(O_k(N)\) steps without multiplying two state variables. While at
level \(s\), the work vector stores the partial path multiplied by \(\eps/h_s\).
An edge displacement \(\pm h_s\alpha_r e_i\) thus requires the addition
of \(\pm L_r e_i\). Moving up a level halves all \(k\) work coordinates.
At the root, \(D_j\) doublings per coordinate complete the division by
\(\eps\) once per stage.

Set \(D_0=0\). Entering stage \(j\), the logical registers satisfy \(S=1+X\),
\(w=0\), and \(\beta=E=2^{-D_{j-1}}\), while the previous stage's output remains
held in \(Y\). Each stage executes four steps.

\paragraph{1. Set the transition width.}
Halve \(\beta\) exactly \(D_j-D_{j-1}=k+2j-1\) times to reach \(\eps\), then
double it \(j^2\) times to reach \(a_0\). This drives the running minimum \(E\)
down to \(\eps\), and no subsequent step size in stage \(j\) falls below it.

\paragraph{2. Visit the leaves.}
Along the forward leaf traversal, issue \code{3} exactly \(M_Q\) times at each
leaf (including the last leaf before turning around) and issue \code{1} or
\code{2} in the appropriate coordinate for each edge move. Retrace the same
edges in reverse order, issuing the opposite moves without advancing \(c\).

\paragraph{3. Visit the parents, up to the root.}
When ascending from level \(s-1\) to level \(s\), halve each of the \(k\) work
coordinates once and halve \(\beta\) another \(2s-1\) times to obtain \(a_s\).
Traverse level \(s\) by the same rule, but scan each forward cell's count
\(M_Q\) in binary: reading its \(B_s\) bits from least to most significant,
issue \code{3} for each one-bit and \code{5} after every bit except the last,
then issue \(B_s-1\) halvings to restore \(\beta=a_s\). Zero counts follow the
same doubling--halving convention. Because the bit expansions are unrolled into
the instruction stream offline, the recurrence performs no data-dependent
branching. During every binary scan the largest trial step satisfies
\begin{equation}\label{eq:trial}
        2^{B_s-1}a_s=2^{k-1}a_{s-1}\le 2^{k-1-kj}\le 1/2 .
\end{equation}
Because the successive pointer advances are nonnegative and sum to one by
\lem{lem:mass}, we maintain \(0\le c\le1\) and \(0\le S\le2\) throughout,
finishing the root with \(S=X\) and \(\beta=E=\eps\) even when the root itself
has zero count.

\paragraph{4. Normalize and release.}
Double each work coordinate \(D_j\) times and issue \code{8}. Because \(S=X\)
at this exact instant, adding one resets \(S\) to \(1+X\) without ever reading
the input \(X\) again. Simultaneously, the work vector clears for the next stage
while the old readout remains visible until the full new vector takes effect.

The next lemma verifies that these four steps preserve the scaling invariant and
keep every intermediate logical work coordinate in \([0,1]\), establishing the
range bounds needed before checking the physical ReLU gates.

\begin{lemma}[Scale of the work vector]\label{lem:scale}
After a move at level \(s\), the work vector equals \(\eps/h_s\) times
the partial sum of \eqref{eq:path} through that edge. At release the
captured vector is \(g_j(X)\). Every intermediate work coordinate belongs
to \([0,1]\).
\end{lemma}
\begin{proof}
The initial partial sum is zero. Multiplying a displacement
\(\pm h_s\alpha_r e_i\) by \(\eps/h_s\) gives exactly \(\pm L_r e_i\).
Since \(h_{s+1}=2h_s\), halving the work vector gives the correct new
scale even when the next level has no edges. During this change the
coordinates can be rescaled in succession because no move or release is
issued between them. Equation~\eqref{eq:convex} and \(\eps\le h_s\)
keep the result in the cube, including after every subtraction.
At the root \(h_j=1\), leaving \(\eps g_j(X)\). Partial doublings in
the final step never exceed the corresponding coordinate of \(g_j(X)\).
Thus all updates use only additions, subtractions and fixed scalar
multipliers. No product or quotient of two state variables is required.
\end{proof}

\subsection{From instructions to actual iterations}\label{sec:frames}
To implement Table~\ref{tab:instructions} in a single fixed layer without
auxiliary clocks or coordinate-specific control lines, we schedule the logical
instructions onto physical frames using two simple timing rules. First, because
each gated update travels through a one-frame pulse and the auxiliary registers
\(E\) and \(H\) refresh one step after \(\beta\) or \(S\) changes, we place
three idle symbols \code{0} initially and at least three idle symbols after
every nonzero instruction; this guarantees that every update and refresh settles
before the next instruction fires. Second, we store the \(k\) logical work
coordinates in a cyclically rotating array so that one fixed update location
serves all coordinates: each coordinate instruction (\code{1}, \code{2},
\code{6}, or \code{7}) is delayed to the earliest allowed frame at which its
target coordinate will reach the array head one step later, and each release
(\code{8}) is delayed to the earliest allowed frame at which the array returns
to its canonical order. Each alignment adds at most \(k-1\) idle symbols, while
scalar instructions use the first allowed frame with no alignment delay.
There are no other waits. Letting \(s_t\in\{0,\ldots,8\}\) be
the resulting symbol at frame \(t\), the program register evolves via
\begin{equation}\label{eq:word}
    P_t=\sum_{\ell\ge0}2s_{t+\ell}17^{-\ell-1},
    \qquad 17P_t=2s_t+P_{t+1},\qquad 0\le P_t\le1 .
\end{equation}
Only \(P_0\) needs to be supplied. The gaps between the even digits allow
affine combinations of pairs of ReLU coordinates to read the symbol.

\begin{lemma}[Synchronous realization]\label{lem:machine}
A single layer of width \(4k+29\) realizes Table~\ref{tab:instructions}
with this schedule and the bounds of \thm{thm:upper}. If \code{8} is
issued at \(b_j\), then \(Y(b_j+1)=Y(b_j)\) and
\(Y(b_j+2)=g_j(X)\). At all other updates the visible vector is retained.
Strict bias sharing adds two coordinates with no extra iterations.
\end{lemma}
The explicit layer equations and frame-by-frame induction are given in
\app{app:rows}. Structurally, the \(4k+29\) coordinates divide into three
blocks: \(17\) coordinates decode the program stream, \(12\) execute the scalar
registers and gated pulses, and \(4k\) hold the rotating work vector, the
visible output, and two vectors of signed difference pulses. In particular,
splitting the running minimum across two coordinates \(F,G\) as \(E=F-G\) with
updates \(F'=\beta\) and \(G'=\rho(\beta-F+G)\) realizes
\(E'=\min(\beta,E)\) in two parallel rows of one layer, and the resulting one-frame lag after a
change in \(\beta\) is absorbed by the three-idle spacing. Figure~\ref{fig:clock}
illustrates how the delayed-emission release at \(t=b_j\) captures the aligned
work vector into difference pulses before clearing it, swapping all \(k\) output
coordinates on the same frame.

\subsection{Counting all frames}\label{app:countframes}
Let \(Q_j\) count the nonidle instructions in stage \(j\). The forward
and return traversals of the leaves alone require
\(2(N-1)\ge N\) moves since \(N=2^{kj}\ge2\). Each uses at least
one frame. Summing the four steps of \app{sec:program} gives
\begin{align}
 Q_j\le{}& (k+2j-1)+j^2+(j^2+kj) \notag\\
          &+N+3\sum_{s=1}^j n_s B_s
             +2\sum_{s=0}^j(n_s-1)+kD_j+1.\label{eq:cost}
\end{align}
Here the first line accounts for step-size preparation and level transitions,
while the second line counts leaf advances, nonleaf binary scans (each using at
most \(B_s\) advances and \(2(B_s-1)\) step-size updates), forward and return
moves across all levels, normalization and release. Each coordinate
requires a final rescaling only once
per stage. The geometric growth of stage lengths bounds the next release
time by a constant times the current leaf count. This suffices throughout
the interval between releases without an assumption of monotone error.

\begin{proof}[Completion of the proof of \thm{thm:upper}]
By \app{app:time}, \(Q_j\le D_k^*2^{kj}\) for
\(D_k^*=k^2+7k+21\). Each instruction costs at most \(k+3\) frames
including its own frame, alignment and the three following idle frames.
The effective release times \(\tau_j=b_j+2\) thus satisfy
\begin{equation}\label{eq:clock}
 2^{kj}\le\tau_j\le3+(k+3)D_k^*\sum_{i=1}^j2^{ki}
       \le B_k^*2^{kj},\qquad B_k^*=3+\frac{(k+3)D_k^*}{1-2^{-k}} .
\end{equation}
The final two frames of delay are covered by the idle frames after
\code{8}. The release times increase strictly and diverge. For
\(\tau_j\le t<\tau_{j+1}\), \lem{lem:machine} gives \(y_t=g_j\), including
through the computation of stage \(j+1\) until the next replacement.
Since \(1+t\le\tau_{j+1}\le B_k^*2^{k(j+1)}\), \lem{lem:path} gives
\eqref{eq:upper}. Before \(\tau_1\) the readout is zero, so the diameter
bound suffices. We can take
\[
                 C_{k,p}=2(B_k^*)^{1/k}\max\{k,F_{k,p}\}.
\]
The same word works for every finite real order. No monotonicity of the
error from one release to the next is assumed.
\end{proof}

\subsection{Offline information and exact prefixes}\label{sec:prefix}
Exact leaf masses determine a stage by summation, subtraction and rounding
down. Alternatively, it suffices to know \(\lfloor\nu(Q)/a_s\rfloor\) at
every cell of level \(s\), for every level of the stage. Subtract the total
already assigned in strict descendants, expressed in units \(a_s\). This
is an integer, so the subtraction commutes with rounding down. An
uncontrolled approximation to a probability could put it on the wrong side
of a rounding threshold. We assume the indicated information is available
offline and make no computability assumption on \(\nu\).

\begin{proof}[Proof of \prop{prop:prefix}]
The first \(T\) symbols of \eqref{eq:word} define the integer
\(m_T=\sum_{t=0}^{T-1}2s_t17^{T-1-t}\).
Replacing the tail by zeros gives \(m_T/17^T\). For a binary alternative let
\[
 b_T=\lceil T\log_2 17\rceil,\qquad
 \widetilde P=2^{-b_T}\left\lceil 2^{b_T}m_T/17^T\right\rceil .
\]
For \(T\ge1\) the upward rounding error is strictly less than
\(2^{-b_T}\le17^{-T}\). In particular
\(\widetilde P\in[m_T/17^T,(m_T+1)/17^T)\).
Write \(R_T=17^T\widetilde P-m_T\) and, backwards,
\(R_t=(2s_t+R_{t+1})/17\). Then \(R_0=\widetilde P\) and
\(0\le R_t<1\) throughout. The initial zero symbol permits the same
zero initialization of the threshold coordinates. The decoder in
\app{app:decoder} therefore produces exactly the required symbols for
\(0\le t<T\). All data rows receive only their indicator values.
Induction gives the same data and output through time \(T\), although
the real decoder coordinates can differ. For strict sharing replace both
copies of the bias together, so the cancellation in \app{app:strict}
still holds. For example, if symbol $s_{T-1}$ orders a release, the
difference pulses are already stored at $T$ and the old output is
still visible. If $s_{T-2}$ orders it instead ($T\ge2$), those pulses
have updated every output at $T$. Neither case uses $s_T$.
At \(T=0\) the visible vector is zero.

\paragraph{One seed for every released map.}
Write $J=\lfloor(\log_2 T)/k\rfloor$ and $D=D_J$, with $D_0=0$.
Use a uniform $X$ on $[0,1)$ and set $X_D=2^{-D}\lfloor 2^D X\rfloor$.
It has the law obtained by interpreting $D$ independent fair bits as
binary fractional digits. No more bits are drawn at a release.
By \eqref{eq:clock}, if $g_j$ is ever visible by time $T$, then $j\le J$.
At stage $j$ each positive $c_r$ and $c_r-\eps$ is a multiple of
$2^{-D}$, since $D\ge D_j$. On every half-open mesh interval
$[a,a+2^{-D})$ the staircase is constant, with the value at $a$.
For $X$ outside the union of $[c_r-\eps,c_r)$ over distinct positive
thresholds, $g_j(X_D)=f_j(X)$. This includes the treatment of
thresholds zero and one in \app{sec:bridges}. Thus the coupling bound
\eqref{eq:transition} holds with $g_j(X_D)$ paired to $f_j(X)$.
The mass allocation and the release times are unchanged. The same
constant in \eqref{eq:upper} works at every frame of this run.

\paragraph{Exact fixed-point execution.}
Put $B=\max\{b_T,D\}$. The initial state on $X_D$ and the program
$\widetilde P$ has denominator dividing $2^B$. In the scalar-source
construction all matrix entries are integers or half-integers.
The biases have denominator dividing $2^B$, even under strict sharing.
If the state at time $t$ lies on the $2^{-B-t}$ grid, all preactivations
at $t+1$ lie on the $2^{-B-t-1}$ grid, and ReLU preserves this grid.
The readout only selects coordinates. Hence $B+T=O_k(T+1)$ fractional
bits suffice throughout. The decoder tail may change, but $0\le R_t<1$
keeps the threshold rows bounded by $16$, including at time $T$.
For a width $m$ the absolute sum of terms in any update row is bounded by
$289(16m+1)$. Thus signed accumulators as well as stored states need
only $O_k(1)$ integer bits. No fractional digit is discarded.

\paragraph{Information needed to describe the target.}
Fix any $C>0$. For all large $T$, choose
$n=\lfloor (1+T)^{1/k}/(32(C+1))\rfloor$. The packing
\eqref{eq:packing} below has mutual $W_1$ distance greater than
$1/(8n)>2C(1+T)^{-1/k}$. By the triangle inequality each law the
decoder can output covers at most one packed target. The seed law
and decoder at this horizon are fixed independently of the target.
Counting possible indices and times therefore gives
\[
                    b+\log_2(T+1)\ge a_*n^k .
\]
This proves the lower bound, even if only one good common time is required.
The two copies of a shared bias in the upper bound encode one index.
\end{proof}

At any fixed finite $p$, taking $T=\lceil(C_{k,p}/\eta)^k\rceil$
gives error at most $\eta$ with $O_{k,p}(\eta^{-k})$ target bits.
A zero base-17 tail codes valid future idle symbols. The directed
dyadic replacement guarantees just the prefix through $T$.

\subsection{Fair-bit budgets for simultaneous orders}\label{app:random}
Let $R(T)$ be a sequence of nonnegative integers. The output is a
deterministic function of at most $R(T)$ independent fair bits with
no further randomness, for fixed target, program and common time.
We allow rate constants to depend on this budget sequence. We claim
that the simultaneous bounds of \thm{thm:upper} through every horizon,
with the seed replaced as in \prop{prop:prefix}, are possible if and
only if
\begin{equation}\label{eq:randombudget}
                    R(T)/\log_2(2+T)\longrightarrow\infty .
\end{equation}
The necessity holds even for unrelated decoders at different horizons.
The sufficiency uses the same layer and finite prefixes of one program
per target for the entire sequence of horizons.

Indeed, padding with unused bits makes the output law an equally
weighted list of $2^{R(T)}$ points with repetitions. On the fixed
two-atom law with weights $1/3,2/3$, the open-ball argument in
\app{sec:mass} gives
\[
    \tfrac12(3\cdot 2^{R(T)})^{-1/p}
        \le C_{k,p}(1+T)^{-1/k}.
\]
The lower limit of $R(T)/\log_2(2+T)$ is thus at least $p/k$ for
every finite $p$.

Conversely, use $d_0=0$ and for integer $s\ge1$ set
\[
 d_s=s\min\left\{s,\inf_{u\in\N,\,u\ge2^{ks}}
            \left\lfloor\frac{R(u)}{2\log_2 u}\right\rfloor\right\}.
\]
The tail minima are nondecreasing. Thus these are nondecreasing integers, $d_s\le s^2$, and $d_s/s\to\infty$.
Replace $s^2$ in the mass exponent by $d_s$. Divisibility at the root
persists. The series in \eqref{eq:mass} converges with $d_{s-1}$ in
place of $(s-1)^2$, and $N\eps=2^{-d_j}=O_{k,p,R}(2^{-pj})$. The nonleaf
digit length is $k+d_s-d_{s-1}\le k+s^2$, so the sum of all lengths
is $O_k(N)$ and the trial-step identity \eqref{eq:trial} still holds.
With $D_j=kj+d_j$, initial preparation, level changes and final
normalization cost $O_k(j+j^2)$ operations. The walk, prefix bounds
and physical induction are unchanged. Thus \eqref{eq:clock} holds
with an adjusted upper constant and the same lower bound.

For $J=\lfloor(\log_2 T)/k\rfloor\ge1$ the required bits satisfy
\[
 kJ+d_J\le \log_2 T+\frac{R(T)}{2k}\le R(T)
\]
for all sufficiently large $T$. Use this many bits in the grid coupling
above, discarding any surplus. For the finitely many earlier horizons
use input zero and enlarge the constants using the cube diameter.
The precision rule also applies to continuous inputs in \app{app:envelope}. This argument is existential, as the infimum defining the schedule need
not be computable. For the optimal fixed-order count see
\app{app:fixedbits}. A simpler logarithmic upper bound also follows
from the linear schedule \eqref{eq:fixed}.

The next section tests the time rate \((1+T)^{-1/k}\) against generators
that may choose all parameters anew at each budget.

\section{A matching lower bound for a fixed source}\label{sec:lower}
A law produced by a finite network may have infinite support. We
distinguish the laws in a finite packing by a common list of comparisons
on their approximating generators. Each comparison uses one coordinate
of the output at one input.

\begin{proof}[Proof of \thm{thm:lower}]
Fix \(d,k,m,\mu,T\), put \(q=T+1\), and let \(n\) be a positive integer
to be chosen. In this section \(N=n^k\).

\paragraph{A packing at distance \(1/(8n)\).}
Partition the cube into \((2n)^k\) congruent cubes. Choose \(2N\) of
their centers and group them into \(N\) disjoint pairs. Distinct centers
are separated by at least \(1/(2n)\). A binary word chooses one center
from each pair, giving mass \(1/N\) to each chosen point. For the constant-weight Hamming construction, see
\citet[proof of Theorem~1.6 with R\'emi Peyre, Claim~1.8]{berger}.
\citet[Proposition~8.2 and Lemmas~8.3--8.4]{private} use
random empirical measures and mass outside the other support. Here we
give the paired version and its constants.

Greedily choose a word and delete the Hamming ball of radius
\(\lfloor N/4\rfloor\) around it until no words remain. If \(H_2\) is the
binary entropy in bits, each ball has size at most \(2^{H_2(1/4)N}\).
Indeed, translate its center to zero. The Bernoulli product law with
success probability \(1/4\) assigns each word of weight at most \(N/4\)
probability at least \(2^{-H_2(1/4)N}\). Consequently the selected laws
\(\nu_1,\ldots,\nu_L\) satisfy
\begin{equation}\label{eq:packing}
  2^{a_*N}\le L\le2^N,\qquad a_*=1-H_2(1/4)>0,\qquad
  W_1(\nu_i,\nu_l)>1/(8n)\quad(i\ne l).
\end{equation}
In fact more than a quarter of the mass of one law belongs to centers
absent from the other. Even a coupling across different pairs must move
this mass by at least \(1/(2n)\).

\paragraph{A common list of comparisons.}
Suppose each selected law admits a witness \(f_i=y_{t_i;\theta_i}\)
with \(0\le t_i\le T\) and \(W_1((f_i)_\#\mu,\nu_i)<1/(32n)\).
Fix these finitely many witnesses before choosing any test. The strict
inequality avoids any need for attainment of an infimum. In detail, if
every selected target had infimum over parameters and common times
strictly below $1/(32n)$, such witnesses would exist. Each witness
can have its own time $t_i$, but this time cannot depend on the input.
Clip the coordinates of \(f_i\) to \([0,1]\), obtaining \(g_i\).
Clipping cannot increase distance to a cube point. It is an auxiliary
operation in the proof and adds no layer to the model. The triangle
inequality and the common-input coupling yield
\begin{equation}\label{eq:common}
  \int \norm{g_i(x)-g_l(x)}_1\,d\mu(x)
    \ \ge\ W_1((g_i)_\#\mu,(g_l)_\#\mu)>1/(16n).
\end{equation}

Draw \(X\sim\mu\), \(I\) uniform on \(\{1,\ldots,k\}\), and \(U_*\)
uniform on \((0,1)\), independently. The subgraph test
\(b_i=\ind_{\{f_i(X)_I>U_*\}}\) has the same answer for \(g_i\).
Integrating first in the threshold and then averaging over the coordinate
gives
\[
 \Pr(b_i\ne b_l)=\frac1k\int\norm{g_i-g_l}_1\,d\mu>\frac{1}{16kn}.
\]
Indeed, fixing $X=x$ and $I=r$, the two answers differ on
$[a,b)\cap(0,1)$, where $a,b$ are the ordered values of
$g_i(x)_r,g_l(x)_r$. Its length is $b-a$ even when either is a
clipping endpoint. Averaging these lengths gives the factor $1/k$.
This uses only bounded measurable quantities. In particular \(\mu\) may
have atoms and need not have a first moment. For \(M=32knN\) independent
triples the probability that some two witnesses give identical strings is
at most
\[
                 \binom L2 e^{-M/(16kn)}\le 2^{2N-1}e^{-2N}<1 .
\]
Thus one common, deterministic list of \(M\) triples separates all \(L\)
witnesses. This is the subgraph and random separation argument of
\citet[Section~12.5, Lemmas~12 and~14]{pollard} on a product space. Its use here requires
no uniform convergence assertion over the parameter class.
The list can depend on this finite choice of witnesses. Having fixed
the list, the bound below covers \emph{all} parameter values on it.
In particular, pairwise separation does not require a union bound over
an uncountable class of possible lists.

\paragraph{Counting the answers.}
There are
\[
              P=md+m^2+2m+km+k
\]
real parameters. Fix the triples just obtained. For each triple and
each time \(0\le t\le T\), enumerate all activation masks for the \(t+1\)
layers, including initialization. Each mask fixes a symbolic path
with at most \(mq\) preactivations and one specified output coordinate
minus its threshold. These are polynomials in the same \(P\) variables.
The initial preactivations have degree at most one. Substituting a fixed
mask either keeps a polynomial or sets it to zero. Each multiplication
by the shared matrix raises degree by at most one, and the affine readout
adds at most one more. Consequently the total degree is at most \(q+1\).

Take the union of these lists over the tests and times, enumerating masks
separately for each test. For a given parameter vector one recovers
a test's path by successively reading its first preactivation signs,
then the signs associated with that prefix, until reaching the output.
Thus we need the union of per-test polynomial lists rather than a
product of per-test masks. There are at most \(2^{mq}\) masks per list.
After discarding duplicates and padding with distinct constants if needed,
we may use
\begin{equation}\label{eq:poly}
                  S=\max\{P+1,Mq(mq+1)2^{mq}\}
\end{equation}
polynomials. A table of their signs in \(\{-,0,+\}\) determines all actual
paths, by choosing the inactive branch when the preactivation is zero.
It also determines the strict output comparisons, including equality at
a threshold. \citet[Corollary~2.1]{gj} bound the number
of consistent sign assignments to \(S>P\) polynomials of degree at
most \(D\ge1\) in \(P\) real variables by \((8eDS/P)^P\). Using the
version that includes zero signs covers both branch and output ties.

To see why zero signs do not require a genericity assumption, choose
one parameter vector for each realized sign table. There are finitely
many such tables, trivially at most $3^S$. Take $\delta>0$ smaller than
every nonzero absolute polynomial value at these representatives,
or any $\delta>0$ if none exists. For each listed polynomial $R$,
the strict signs of $(R-\delta,R+\delta)$ at the representatives
encode negative, zero and positive by $(-,-),(-,+),(+,+)$.
This doubles the number of polynomials without increasing degree.
Only the sign count is at issue here. No network or test threshold
is perturbed.

For a fixed time, the signs of the first-layer preactivations select
the first mask. The signs obtained along any continuation of this
mask agree at the next layer, since preactivations there depend only
on the preceding masks. Inducting gives a unique realized mask under
the inactive-at-zero convention, even if several masks agree in value.
Thus for each sign table the choice of a common output time gives at most
\(q\) strings of length \(M\). This is precisely where the common-time
condition enters. Combining with \eqref{eq:packing} gives
\begin{align}
 a_*N&\le\log_2 L
 \le \log_2 q + P\log_2\big(8e(q+1)S/P\big) \notag\\
 &\le C_{d,k,m}\big(q+\log_2(N+1)\big).\label{eq:capacity}
\end{align}
Indeed \(M\le32kN^2\), and in \eqref{eq:poly} the mask count contributes
\(mq\) after taking logarithms. All remaining factors involving \(q\)
cost \(O_m(1+\log q)\) in the logarithm. Retaining the polynomial count
allows the sample term and time term to add.

\paragraph{Choosing the resolution.}
Take \(A\ge1\) so large that \(C_{d,k,m}/A<a_*/2\) and
\(C_{d,k,m}\log_2(u+1)/u<a_*/2\) for every \(u\ge A\).
Set \(n=\lceil(Aq)^{1/k}\rceil\). Then \(N\ge Aq\), contradicting
\eqref{eq:capacity}. For at least one selected law, every witness has
\(W_1\) error at least
\[
                  \frac{1}{32n}\ge\frac{q^{-1/k}}{64A^{1/k}} .
\]
The same target works for every \(p\ge1\), including infinity, by
monotonicity under each coupling. Restricting the bias cannot decrease
the infimum. This proves \eqref{eq:lower}, also for \(T=0\).
For the uniform source, take the time \(t=T\) in \thm{thm:upper} at each
of the two sufficient widths. At any larger width, append zero coordinates
with zero incident weights and biases. This preserves the trajectory and,
where required, equality of the biases.
\end{proof}

\paragraph{The common stopping time.}
Take $d=k=m=1$ and strict bias sharing, $U=0$, $a=b=1$,
$W=-1$, $V=1$, $c_0=0$. At times zero and one the outputs are
one and zero for every seed. For $M$ distinct inputs with threshold
$1/2$ this fixed network yields just two strings. Allowing the
time to depend arbitrarily on the input yields all $2^M$ strings.
The common-time count cannot cover such a rule.

\section{The endpoint and the cost of input sensitivity}\label{sec:limits}
The two vertices in $\pair$ determine the minimax error at infinity
and give a slope lower bound at every finite order. The uniform law on
the cube gives the other lower bound. We then construct programs that
attain the larger of the two bounds.

\subsection{Connected support at infinite order}
A transition between two separated sets may occupy a short interval
of the input and thus contribute little to any fixed finite moment.
If the target support is the union of two closed sets of positive mass
at distance $\delta>0$, connectedness of the generated support forces
$W_\infty$ error at least $\delta/2$ \citep{tanielian}.
For the opposite vertices the constant map to the center attains this
bound and has the same worst-case error over all cube laws. A bound
uniform in finite $p$ would give a contradiction by taking $p$ to
infinity at a sufficiently late fixed time.

\begin{proof}[Proof of \prop{prop:endpoint}]
For any continuous \(f:[0,1]\to\R^k\), the support of \(\law{f}\) is
\(f([0,1])\). The image is compact, and an open neighborhood of any image
point has a nonempty relatively open preimage of positive uniform mass.
Thus the support is connected.

More generally suppose a target has support \(F_1\cup F_2\) with both
closed sets of positive target mass and at distance \(\delta>0\).
If \(W_\infty(\law{f},\nu)<\delta/2\), some coupling moves points distance
at most \(q<\delta/2\) almost surely. The generated law is then supported
in the union of the two disjoint closed \(q\)-neighborhoods and gives each
positive mass. This contradicts connectedness. For \(\pair\) we have
\(\delta=k\). Every finite iterate of \eqref{eq:model} is continuous.
Conversely the constant center readout, obtained with \(V=0\) and
\(c_0=\mathbf1/2\), costs at most \(k/2\) against every cube law.
This proves equality in the classes in \eqref{eq:minimax}, including
strict bias sharing. The center need not be the time-zero output of the
particular recurrence used for \thm{thm:upper}.

Suppose the same trajectory for \(\pair\) had a uniform finite-order
constant. Fix a time so large that all its finite-order errors are
bounded by some \(a<k/2\). Choose \(a<b<q<k/2\). For every positive
integer \(p\), take a coupling with \(p\)-th moment root below \(b\).
Each closed \(q\)-ball around a target vertex must carry generated mass
at least \(1/2-(b/q)^p\), by Markov's inequality. The generated law is
fixed as \(p\) increases. Both disjoint balls therefore have mass at
least \(1/2\), giving the same contradiction. No exchange of a limit
with the minimax optimization is needed.
\end{proof}

\subsection{Mass in the gap between the vertices}\label{sec:cross}
At finite orders the error depends on the length of the interval on
which the first coordinate crosses $[1/4,3/4]$. A Lipschitz bound
gives a lower bound on this length and hence on the mass far from both
vertices.

Suppose \(f:[0,1]\to\R^k\) is continuous with
\(W_1(\law{f},\pair)<1/8\). Its first coordinate must visit both below \(1/4\)
and above \(3/4\); otherwise supplying one of the two vertices with mass \(1/2\)
would alone cost at least \(1/8\). Reversing the source interval if needed,
start at a point where the first coordinate is below \(1/4\), take the first
subsequent point where it hits \(3/4\), and take the last hit of \(1/4\) before
that. Throughout the intervening subinterval, of length \(\ell\), the first
coordinate stays in \([1/4,3/4]\), so every image point lies at distance at
least \(1/4\) from both vertices. Consequently,
\begin{equation}\label{eq:cross}
        W_p(\law{f},\pair)\ge\tfrac14\ell^{1/p},\qquad
        \ell\ge\frac{1}{2\Lip(f)}\quad\text{if }\Lip(f)<\infty.
\end{equation}
Although \citet[Proposition~3.1 and Theorem~3.2]{steph}
obtain the sharper one-dimensional \(W_1\) constant \(1/(4K)\) for two endpoints
under a Lipschitz budget \(K\) at least two, the elementary estimate
\eqref{eq:cross} suffices to govern all time exponents. 
\begin{proof}[Proof of the lower bounds in \prop{prop:lip}]
Each finite iterate is Lipschitz, and for \(\pair\) the hypothesis on
\(W_1\) in \eqref{eq:cross} holds at all sufficiently late times.
Combining \eqref{eq:cross} with \eqref{eq:upper} gives, for every fixed
finite \(p\),
\begin{equation}\label{eq:liplower}
          \Lip(y_t)\ge \tfrac12(4C_{k,p})^{-p}(1+t)^{p/k}.
\end{equation}
For any \(D>0\) choose a single finite \(p>kD\) with \(p\ge1\). Dividing
by \((1+t)^D\) gives the first assertion. This argument uses the same
functions at different orders and only the specified two-atom target.

For a fixed order $p$, \eqref{eq:liplower} remains necessary when only
the bound at $p$ is assumed, since $W_1\le W_p$. For a second target
take uniform measure on the cube. Put $a=(1+t)^{-1/k}$. If the
$W_p$ error is at most $Ca$, a coupling of mean cost at most
$(C+1)a$ places at least half of the cube volume within
$r=2(C+1)a$ of the image. Partition the parameter interval into
$\max\{1,\lceil L/r\rceil\}$ equal pieces for $L=\Lip(y_t)$.
Balls of radius $r$ around their left images cover the image. The
$r$-neighborhood therefore has volume at most $(1+L/r)(4r)^k$.
For all sufficiently large $t$, $(4r)^k<1/4$ forces
$L\ge 4^{-k-1}r^{1-k}$. The two examples give a worst-case lower
bound of constant times $(1+t)^{\max\{p,k-1\}/k}$. Neither argument
imposes any relation between the maps at different times.
\end{proof}

\subsection{Interpolating a quantile transport for \texorpdfstring{$1\le p\le k$}{1 <= p <= k}}\label{app:low}
We prove the upper bound of \prop{prop:lip} on the same physical
layer as \thm{thm:upper}. Write $h=2^{-j}$, $N=h^{-k}$,
$\lambda=\max\{p,k-1\}$ and $L=k h^{-\lambda}$. By
\app{app:entropy}, take a $1/k$-H\"older surjection
$H:[0,1]\to\cube$ with constant $K_k$ in $\ell_1$ and a
nondecreasing quantile $Q$ such that $H(Q(X))$ has law $\nu$.
Choose $Q(0)=0$ and $Q(1)=1$. Set $f=H\circ Q$ on $(0,1)$ and
$f(0)=f(1)=\mathbf0$ to permit a closed walk. Its law is unchanged.
For any nontrivial closed interval $I=[a,b]\subset[0,1]$, set
\[
  D_I=K_k(Q(b)-Q(a))^{1/k}
           +k\,\ind_{\{a=0\ \mathrm{or}\ b=1\}} .
\]
Then $\norm{f(x)-f(y)}_1\le D_I$ for $x,y\in I$.
For any partition into intervals with disjoint interiors,
\begin{equation}\label{eq:oscillations}
 \sum_I D_I^k\le 2^{k-1}(K_k^k+2k^k).
\end{equation}
This uses telescoping of the quantile increments, even at atoms.

\paragraph{The bisection rule.}
Start with $[0,1]$. A current interval $I$ of length greater than $1/N$
is bisected exactly when on \emph{both} halves the chord between endpoint
values of $f$ has slope at most $L$ in $\ell_1$. Otherwise stop.
Also stop at length $1/N$. The initial chord has zero slope,
so all retained chords obey the cap. Connect endpoints on terminal
intervals to form a continuous polygon $g$ with $\Lip(g)\le L$.
On a terminal interval $I$ the error is at most $D_I$ by convexity.
At most $N$ terminal intervals occur. For every $a>0$, by
\eqref{eq:oscillations} and the finite sequence norm inequality,
\[
                \sum_I D_I^a\le C_{k,a} N^{(1-a/k)_+}.
\]
On the shortest cells the integrated $p$th power of the error is
bounded by $N^{-1}\sum_I D_I^p=O_k(h^p)$ for $p\le k$.
At any earlier stop one half violates the cap, so
$L|I|/2<D_I$. These intervals contribute at most
\[
      \frac2L\sum_I D_I^{p+1}
        \le C_{k,p}h^{\lambda-(k-p-1)_+}
        = C_{k,p} h^p.
\]
The equality covers $p=k$ as well as $p=k-1$ when $k\ge2$. There is no logarithmic loss.

\paragraph{Returning to uniform knots.}
All terminal endpoints are multiples of $1/N$. At $i/N$ for
$0\le i\le N$, round every coordinate of $g$ down to the grid
$h\mathbb Z\cap[0,1]$, obtaining $v_i$. Join consecutive $v_i$ by
straight segments to get $g_j$. The endpoints are zero.
Each small interval lies in one chord of $g$, so
$\|g_j-g\|_{\infty,\ell_1}\le kh$ and
$\Lip(g_j)\le L+2khN\le 3L$. Coupling through $X$ proves
$W_p(\law{g_j},\nu)=O_{k,p}(h)$. For $a=1$ and $a=p$ we also have
\begin{equation}\label{eq:chordcost}
  \sum_{i=1}^N\norm{v_i-v_{i-1}}_1^a
    \le 2^{a-1}\left(\sum_I D_I^a + N(2kh)^a\right)
    \le C_{k,p} N h^a.
\end{equation}
Indeed subdividing an affine segment cannot increase the sum of
powers of its lengths for $a\ge1$. The second term pays for rounding.

\paragraph{Execution on the original layer.}
Now $D_j=kj$ in the program, unrelated to the interval bounds $D_I$.
At stage entry halve $\beta$ exactly $k$ times from $2^{-k(j-1)}$.
After refresh, $E=\beta=\eps=1/N$. For each $i=1,\dots,N$, advance
the pointer once before issuing any moves from $v_{i-1}$ to $v_i$.
Move one coordinate at a time in steps of $\pm h$, monotonically in
each coordinate. An empty path still has its pointer advance.
All vertices stay in the cube and all moves in this group share
threshold $i/N$. Their ramps telescope to the chord on
$[(i-1)/N,i/N]$. Formula \eqref{eq:convex} applies after every
individual move. Store $\eps/h$ times the partial sum, exactly as in
\lem{lem:scale}. The layer thus adds or subtracts the unnormalized
ramp without clipping. At the end the $N$ advances give $S=X$ and $\beta=E=\eps$.
Double each coordinate $(k-1)j$ times, zero times when $k=1$.
This recovers $g_j(X)$ while staying in the cube. Issue \code{8}.

There are $N$ advances and, by \eqref{eq:chordcost} with $a=1$,
$O_{k,p}(N)$ moves. Preparation and normalization use $O_k(1+j)$
instructions. Only the emitted instructions, chosen offline, are
needed during execution. Constructing the polygon may require
information about the target quantile beyond finite cell masses.

\subsection{Ordering residual allocations for \texorpdfstring{$p>k$}{p > k}}\label{app:high}
The preceding estimate on the shortest intervals uses $p\le k$.
For $p>k$ we instead change both the precision and the order of the
mass allocation walk. Put $q=p-k$, choose $\delta=q/2$, and at stage
$j$ set
\begin{equation}\label{eq:tent}
  d_s=\lceil qs+\delta\min\{s,j-s\}\rceil,\qquad
  a_s=2^{-kj-d_s},\qquad 0\le s\le j .
\end{equation}
Then $d_0=0$ and the nonnegative increments are at most
$\lceil q+\delta\rceil$. The root unit is
$\eps=a_j=2^{-D_j}$ with $D_j=\lceil pj\rceil$, so
$h^p/2<\eps\le h^p$. The extra precision away from the two ends
sums the transport costs without increasing $D_j$.

Apply \eqref{eq:round} with these units. Divisibility and the
strict residual bound still give total mass one and nonleaf
lengths $B_s=k+d_s-d_{s-1}$. In units of $(kh)^p$ the cost is
at most
\[
  1+2^p\sum_{r=0}^{j-1}2^{qr-d_r}
   \le 1+2^p\sum_{r=0}^{j-1}2^{-\delta\min\{r,j-r\}}
   \le 1+\frac{2^{p+1}}{1-2^{-\delta}} .
\]
This need not be uniform as $p$ decreases to $k$.

\paragraph{Sum of the powers of jump lengths.}
Start at the root corner, visit each node before its children,
and complete a child's entire subtree before the next child. Return
to the parent corner after each child. A node receives its allocation
only on entry. The pointer follows these precomputed allocations,
already determined bottom up. Between parent and child corners at most
$k$ single-coordinate steps of the child's side length suffice.
Use a shortest coordinate path in the parent cell's closure and
reverse it on return. Empty subtrees and coincident corners are
allowed. This is a closed walk from zero, with all thresholds
nondecreasing multiples of $\eps$. As before let $f_j$ be the
staircase and $g_j$ the ramp sum. The staircase has law
$\widehat\nu_j$ and every ramp prefix is in the cube by
\eqref{eq:convex}.

Combine all moves at each positive threshold into one displacement.
Except for a possible final return to zero, these displacements join
successive positive-mass visits. A zero threshold is already fully
active at every input and costs nothing. In the list of positive visits
below a node, its own visit and the child subtrees form at most
$1+2^k$ consecutive blocks. Delete the empty blocks. Every jump whose
lowest common ancestor is this node crosses one block boundary, so
there are at most $2^k$ such jumps of length at most $kh_s$ at a
level-$s$ node. This includes the case where the node itself is the
earlier endpoint. Thus the lengths $\ell_i$ of the combined jumps
at positive thresholds satisfy
\begin{equation}\label{eq:jumpbound}
 \sum_i\ell_i^p\le k^p+2^kk^p\sum_{s=1}^j n_s h_s^p
 \le k^p+\frac{2^k k^p}{1-2^{-(p-k)}} .
\end{equation}
The first term includes any return at threshold one. Distinct ramps
have disjoint interiors. On a ramp of length $\eps$ the discrepancy
from the staircase is at most the corresponding $\ell_i$. It follows
that
\[
 \mathbb E\norm{g_j(X)-f_j(X)}_1^p\le\eps\sum_i\ell_i^p
      =O_{k,p}(h^p),\qquad
 \Lip(g_j)\le k/\eps\le 2k h^{-p}.
\]
The discrete transport bound and the triangle inequality prove the
stage estimate.

\paragraph{Rescaling on descent as well as ascent.}
Enter the stage by halving $\beta$ exactly $D_j-D_{j-1}$ times
and waiting for the standard refresh. Start at the root with
$E=\beta=\eps$ and zero work. At a node of level $s$, use the
binary scan of \app{sec:program} with $B_s$ digits, restoring
$\beta=a_s$ at the end. Leaves instead use unary advances.
The largest binary trial step remains
$2^{B_s-1}a_s=2^{k-1}a_{s-1}\le1/2$.
To descend, first double each work coordinate once and double
$\beta$ exactly $d_s-d_{s-1}$ times. Now move to the child at
scale $h_{s-1}$. On return, reverse the spatial path at this child
scale using the new cumulative threshold, then undo the scale and
step changes by halvings. Perform the scale changes even for
coincident corners. No moves or releases occur partway through
a scale change.

The work vector at any completed move at scale $h_s$ is the
partial ramp sum multiplied by $\eps/h_s$. The same identity holds
after rescaling at a stationary vertex, with the new scale.
Both factors before and after each change are at most one, since
$\eps\le h$. Each individual coordinate therefore remains in $[0,1]$
throughout. The pointer increases by the allocated masses to one,
so $S=X$ at the end, and the running minimum stays at $\eps$.
Back at the root $\beta=\eps$, and $D_j$ doublings per coordinate
recover $g_j(X)$ before release.

There are at most $2N$ nodes. Each tree edge costs $O_{k,p}(1)$
instructions including the return and both scale changes. Every
nonleaf scan costs $O_{k,p}(1)$, leaf advances total at most $N$,
and normalization costs $kD_j=O_{k,p}(j)$. Even with zero leaf
counts there are $N$ descents to leaves, each including a scale
change. Thus there are at least $N$ and at most $O_{k,p}(N)$
instructions.

\begin{proof}[Completion of \prop{prop:lip}]
For either order range, use the scheduling rule of \app{sec:frames}
on the specified program. The proofs of \eqref{eq:lag} and
\eqref{eq:phase} use only the fixed rows. The pulse induction in
\app{app:induction} applies because $0\le S\le2$, $0<E,\beta\le1$,
the work stays in the cube, and every release occurs with $S=X$.
These checks include all waiting frames, strict sharing and the
return to stage entry with $\beta=E=2^{-D_j}$.
Consequently $2^{kj}\le\tau_j\le C_{k,p}2^{kj}$ as in
\eqref{eq:clock}. Until the next release the error is
$O_{k,p}(h)=O_{k,p}((1+t)^{-1/k})$ and the slope is
$O_{k,p}(h^{-\lambda})=O_{k,p}((1+t)^{\lambda/k})$.
Before the first release the map is zero. The layer, state and
parameter bounds have not changed.
\end{proof}

\subsection{Sharp random-bit count at a specified order}\label{app:fixedbits}
For a given $T\ge1$ take $J=\lfloor(\log_2 T)/k\rfloor$ and use
$D_J=kJ$ bits for $p\le k$ or $D_J=\lceil pJ\rceil$ bits for
$p>k$. Use the left grid coupling of \app{sec:prefix}.
At each visible stage $j\le J$, for $p\le k$ the continuous and
rounded inputs lie in the same knot interval of length $1/N$
almost surely. Their images differ by at most its chord length.
The extra $p$th moment is thus at most
$N^{-1}\sum_i\norm{v_i-v_{i-1}}_1^p=O_{k,p}(h^p)$ by
\eqref{eq:chordcost}. For $p>k$ all ramp endpoints align with the
grid. Outside the ramps the rounded map equals the real-input
staircase, and on each ramp the discrepancy is bounded by its
combined jump length. Hence \eqref{eq:jumpbound} gives the same
rate. The target index and register argument of \prop{prop:prefix}
still applies with the new $D_J$.

Conversely $R$ fair bits give at most $2^R$ distinct outputs.
For a uniform cube target with $W_p$ error at most $C(1+T)^{-1/k}$,
balls of radii $2(C+1)(1+T)^{-1/k}$ about these outputs must cover
at least half the cube volume. This requires
$R\ge\log_2(1+T)-O_{k,C}(1)$. The fixed two-atom law of
\app{app:random} requires
$R\ge (p/k)\log_2(1+T)-O_{k,p,C}(1)$. Both bounds apply even if
only the terminal error matters. This proves the stated sharp
leading coefficient. It concerns a worst-case cap on independent
fair bits, with no assertion about expected bit length.

\subsection{A simpler schedule with a weaker slope bound}\label{app:simple}
For comparison, the original serpentine walk also admits a
fixed-order version with explicit time constants. This alternative
requires only the original cell mass information.
\begin{proof}[Direct calculation]
For a preselected \(p\) let \(r=\lceil p\rceil\). Change the precision
schedule from \(s^2\) to \(rs\), so that
\begin{equation}\label{eq:fixed}
           a_s=2^{-kj-rs},\quad B_s=k+r\quad(s\ge1),\quad
           D_j=(k+r)j,\quad \eps=2^{-(k+r)j}.
\end{equation}
At level zero use \(a_0=2^{-kj}\) and unary counts as before.
The residual and ramp estimates still give \(O_{k,p}(2^{-j})\)
error since \(p-k-r<0\) and \(2N\eps=2\cdot 2^{-rj}\le2h^p\).
The instruction alphabet and physical layer are unchanged. The encoded
instruction sequence changes with the schedule. The revised
counts and constants are detailed in \app{app:time}, giving the same
all-time rate at this \(p\). By \lem{lem:path}, the stage map has
Lipschitz constant at most \(k2^{(k+r)j}\). Even a zero-weight leaf
requires a visit. Since \(N=2^{kj}\ge2\), its round trip takes at least
\(2(N-1)\ge N\) frames, so \(\tau_j\ge2^{kj}\).
On \(\tau_j\le t<\tau_{j+1}\) we obtain
\[
           \Lip(y_t)\le k(2^{kj})^{1+r/k}\le k(1+t)^{1+r/k}.
\]
The initial readout is constant until the first release.
\end{proof}

\subsection{Eventual slope bounds for simultaneous orders}\label{app:envelope}

\begin{proof}[Proof of Corollary~\ref{cor:envelope}]
Fix $k$ and a sequence of finite real numbers $L_t$ that is positive
for all sufficiently large $t$. We use one $X\sim\unif$ throughout.
In each version the fixed part of the generator depends only on $k$.
The constants and the time from which the bound holds are uniform in
$\nu\in\cP(\cube)$.

\paragraph{Necessity at every late time.}
Consider $\pair$. For any $D>0$ choose a fixed finite $p\ge1$ with
$p>kD$. Since $W_1$ tends to zero, \eqref{eq:cross} gives, eventually,
\[
 \frac{L_t}{(1+t)^D}\ \ge\
 \frac{\Lip(y_t)}{(1+t)^D}\ \ge\
 \tfrac12(4C_{k,p,L_\bullet})^{-p}(1+t)^{p/k-D}\ \longrightarrow\ \infty .
\]
For each $D$, the lower limit of $\log L_t/\log(2+t)$ is therefore
at least $D$, since $\log(1+t)/\log(2+t)\to1$. This proves divergence
to infinity. An infinite subsequence bounded by any one polynomial
already contradicts the estimate, however sparse the subsequence.

\paragraph{Choosing one infinite word.}
Conversely, suppose the logarithmic ratio tends to infinity.
Set $R(t)=0$ for $L_t\le0$ and otherwise set
$R(t)=\max\{0,\lfloor\log_2(L_t/k)\rfloor\}$.
A constant shift and rounding preserve $R(t)/\log_2(2+t)\to\infty$.
Following the precision rule of \app{app:random}, set
\[
 d_0=0,\qquad
 m_s=\min\left\{s,\inf_{\substack{u\in\N\\u\ge 2^{ks}}}
               \left\lfloor\frac{R(u)}{2\log_2 u}\right\rfloor\right\},
 \qquad d_s=s m_s\quad(s\ge1),\qquad D_j=kj+d_j .
\]
Each infimum is the minimum of a nonempty set of nonnegative
integers. The tails shrink as $s$ increases, so $m_s$ is nondecreasing.
For any integer $M$, all terms on a sufficiently late tail are at
least $M$, and eventually $s\ge M$ as well. Thus $d_s/s\to\infty$,
$d_s$ is nondecreasing and $0\le d_s\le s^2$. Neither monotonicity
nor computability of $L_\bullet$ is required. This is an offline
choice for all stages. We use no rounding of the input.

\paragraph{Error and time with variable increments.}
At stage $j$ set $N=2^{kj}$, $h=2^{-j}$, $a_s=N^{-1}2^{-d_s}$
and $\eps=a_j$. Use \eqref{eq:round} and the walk of
\app{sec:bridges}. All units divide one and are multiples of $a_j$,
so the root remainder is zero. Repeating the levelwise sum of \lem{lem:mass} with these units gives
$W_p^p(\nu,\widehat\nu_j)\le(kh)^p A$, where we use the constants
\[
 A=1+\sum_{s\ge1}2^{ps-k(s-1)-d_{s-1}}<\infty,\qquad
 \mathcal H=\sup_{j\ge1}2^{pj-d_j}<\infty .
\]
Indeed, for each fixed finite $p$ we have $d_r\ge(p+1)r$
eventually, so the summands are at most $2^p2^{-(k+1)(s-1)}$
on a tail. In particular $N\eps=2^{-d_j}\le \mathcal H h^p$. The first
inequality of \eqref{eq:transition} now gives stage error at most
$k(A^{1/p}+(2\mathcal H)^{1/p})h$ by the triangle inequality. Both $A$ and $\mathcal H$ may depend on $k,p,L_\bullet$.

Write $\Delta_s=d_s-d_{s-1}$. The strict residual bound gives
$M_Q<2^{B_s}$ for $B_s=k+\Delta_s$ at nonleaves. Even a zero
increment needs only $k$ bits and no change of mass unit.
The largest trial is $2^{B_s-1}a_s=2^{k-1}a_{s-1}\le1/2$.
Prepare by halving $\beta$ from $2^{-D_{j-1}}$ exactly $k+\Delta_j$
times, then double it $d_j$ times. At level changes halve $\beta$
$\Delta_s$ times and each work coordinate once. Restore $\beta=a_s$
after every scan, including zero counts. All step sizes after preparation
are at least $\eps$, so the refreshed running minimum at every move
and at release is $\eps$. The scaling invariant of \lem{lem:scale} is
unchanged, and the end values are $S=X$, $\beta=E=\eps$.

Large jumps in precision cause no time loss. In the notation of
\app{app:countframes}, the scan lengths and total nonidle count obey
\[
 \begin{aligned}
 \sum_{s=1}^j n_s B_s
   &\le N\sum_{s\ge1}2^{-ks}(k+s^2)\le(k+6)N,\\
 Q_j&\le k+\Delta_j+d_j+(kj+d_j)+N+3(k+6)N+4N+kD_j+1
       \le C_k N .
 \end{aligned}
\]
Here the two $d_j$ terms pay for preparation and level changes,
and $kD_j$ pays for final normalization. We used $j\le N$ and
$j^2\le2N$. The leaf walk alone costs at least $N$ moves.
With the alignment and idle frames of \app{sec:frames}, geometric
summation as in \eqref{eq:clock} gives
$2^{kj}\le\tau_j\le C'_k2^{kj}$ with $C'_k$ independent of the cap
and target.

\paragraph{The visible map at an arbitrary frame.}
By \app{app:rows}, issuing a release at $b_{j+1}$ leaves $g_j$
visible even at $b_{j+1}+1$. The entire vector is published
at $\tau_{j+1}=b_{j+1}+2$. Hence $y_t=g_j$ for
$\tau_j\le t<\tau_{j+1}$, and
$1+t\le C'_k2^{k(j+1)}$ gives the required all-time rate.
Before $\tau_1$ the zero map has slope zero and error at most $k$,
which the same uniform time bound absorbs.

For each repeated threshold the edge vectors telescope to one
displacement of norm at most $k$. At threshold zero its coefficient
is identically one. At threshold one it finishes at $x=1$.
Distinct positive thresholds are multiples of $\eps$, so ramp
interiors are disjoint. At a shared endpoint the preceding ramp
has value one and the next has value zero. Splitting any interval
at these knots gives $\Lip(g_j)\le k2^{D_j}$ on the closed domain.

Now take $t$ sufficiently large that $J=\lfloor(\log_2 t)/k\rfloor
\ge1$, $L_t\ge k$, and $R(t)\ge2\log_2 t$. These conditions depend
only on $k,L_\bullet$. If a stage $j$ is visible, $2^{kj}\le t$
implies $j\le J$. Since $t$ itself occurs in the tail for $m_J$,
\[
 D_j\le D_J=kJ+Jm_J
 \le \log_2 t+\frac{J R(t)}{2\log_2 t}
 \le \log_2 t+\frac{R(t)}{2k}\le R(t).
\]
Thus $\Lip(y_t)\le k2^{R(t)}\le L_t$. Earlier exceptional values
of $L_t$ impose no slope condition. Sampling only release times
would leave dips between releases unchecked.

In particular the same time threshold works regardless of which
stage a target has reached. The infinite word in \eqref{eq:word} depends on $\nu,L_\bullet$ and
$k$ alone. The ordinary layer changes only $P_0\in[0,1]$ at
initialization. Under \app{app:strict} both designated shared biases
receive that same value and cancel in the program update. No matrix
or readout changes and the state and parameter bounds of
\thm{thm:upper} persist. This proves existence under the prescribed
cap, without requiring saturation or controlling hidden-state or
parameter sensitivity. A grid rounding of $X$ as in \app{sec:prefix}
can introduce jumps and would not justify the slope bound.
\end{proof}

\section{Synchronous layer and timing constants}\label{app:rows}
This appendix proves \lem{lem:machine} and supplies the explicit timing
constants used in \app{sec:execute} and \app{sec:limits}. We specify the
decoder rows (\app{app:decoder}) and the scalar and vector data rows
(\app{app:data}), verify the frame-by-frame induction and amplitude bounds
(\app{app:induction}), carry out the strict bias-sharing reduction
(\app{app:strict}), and compute the explicit stage-cost constants for both
precision schedules (\app{app:time}). Throughout, a prime denotes the state one
iteration later, every right-hand side reads only the \emph{old} state, affine
abbreviations expand directly into row weights, and an outer ReLU is omitted
only where nonnegativity is already guaranteed.

\subsection{The seventeen decoder coordinates}\label{app:decoder}
We begin with the endogenous program decoder, which extracts one-hot instruction
indicators for \(s_t\in\{0,\ldots,8\}\) and advances the base-17 register
without any within-step composition. Use \(P\) together with the eight
threshold pairs \(A_i,B_i^\circ\) (\(1\le i\le8\)). At a state representing
\eqref{eq:word} we maintain
\[
     P=P_t,\qquad A_i=\rho(17P-2i+1),\qquad
     B_i^\circ=\rho(17P-2i).
\]
Set \(P=P_0\) initially, the only target-dependent bias in the ordinary
model. The other sixteen initial values are zero, since the first symbol
is zero and \(17P_0\le1\). Form the affine expressions
\begin{equation}\label{eq:indicator}
 J_i=A_i-B_i^\circ,\quad J_9=0,\quad I_i=J_i-J_{i+1},\quad
 R=17P-2\sum_{i=1}^8 J_i .
\end{equation}
For the idle symbol also set \(I_0=1-J_1\) as an affine abbreviation.
If \(s_t<i\) for \(1\le i\le8\), then \(17P\le2i-1\), and if \(s_t\ge i\), then \(17P\ge2i\).
Thus \(J_i=\ind_{\{s_t\ge i\}}\) and \(I_i=\ind_{\{s_t=i\}}\), also at
equality. Since \(\sum_{i=1}^8 J_i=s_t\), we have \(R=P_{t+1}\). The rows
\begin{equation}\label{eq:decode}
      P'=\rho(R),\qquad
      A_i'=\rho(17R-2i+1),\qquad (B_i^\circ)'=\rho(17R-2i)
\end{equation}
preserve the required values by induction. In particular the last two
rows use the affine expression for \(R\), with no within-step evaluation
of \(P'\). The coefficient of \(P\) in \(17R\) is \(289\) and those of
the auxiliary coordinates have magnitude \(34\). Each threshold
coordinate lies in \([0,16]\). The circles distinguish these coordinates
from the digit lengths in \eqref{eq:bits}.

\subsection{Scalar registers and the work array}\label{app:data}
Next we specify the data rows driven by the decoded indicators \(I_i\): twelve
scalar coordinates maintain the pointer, step size, running minimum, and
single-frame pulses, while \(4k\) vector coordinates realize the rotating work
array and synchronized output release. Introduce the twelve scalar coordinates
\[
 S,\ H,\ \beta,\ F,\ G,\ C,\ B_-,\ B_+,\ L_+,\ L_-,\ U_-,\ U_+ .
\]
Initialize \(S=1+X\), \(\beta=F=1\), with all the others zero.
The input coefficient in the \(S\) row is one. Every other input row
is zero. Write \(E=F-G\). For the rotating work array \(u_1,\ldots,u_k\)
defined below, write \(u_\star=u_2\) for \(k>1\), and \(u_\star=u_1\)
for \(k=1\). The scalar rows are
\begin{equation}\label{eq:scalar}
\begin{aligned}
 S'&=\rho(S-C+I_8),             & H'&=\rho(1-S),\\
 \beta'&=\rho(\beta-B_-+B_+),   & C'&=\rho(\beta+I_3-1),\\
 F'&=\beta,                     & G'&=\rho(\beta-F+G),\\
 B_-'&=\rho(\beta/2+I_4-1),     & B_+'&=\rho(\beta+I_5-1),\\
 L_+'&=\rho(F-G-H+I_1-1),      & L_-'&=\rho(F-G-H+I_2-1),\\
 U_-'&=\rho(u_\star/2+I_6-1),  & U_+'&=\rho(u_\star+I_7-1).
\end{aligned}
\end{equation}
Use \(4k\) additional coordinates \(u_i,d_{+,i},d_{-,i},Y_i\)
for \(1\le i\le k\), initialized to zero. The readout selects \(Y\)
with zero bias. The rows are
\begin{equation}\label{eq:vector}
\begin{aligned}
 u_i'&=\rho(u_{i+1}-I_8) &&(1\le i<k),\\
 u_k'&=\rho(u_1+L_+-L_--U_-+U_+-I_8),\\
 d_{+,i}'&=\rho(u_i-Y_i+I_8-1) &&(1\le i\le k),\\
 d_{-,i}'&=\rho(Y_i-u_i+I_8-1) &&(1\le i\le k),\\
 Y_i'&=\rho(Y_i+d_{+,i}-d_{-,i}) &&(1\le i\le k).
\end{aligned}
\end{equation}
Together \eqref{eq:decode}, \eqref{eq:scalar} and \eqref{eq:vector}
specify the entire update. In particular \(I_i\) is endogenous and
there is no external instruction input.

\subsection{Induction on issue times}\label{app:induction}
With all \(4k+29\) row equations fixed, this subsection verifies the timing
claims of Table~\ref{tab:instructions} and Figure~\ref{fig:clock} by induction
on issue frames, confirming that inactive gates remain zero, active pulses obey
the logical invariants of \app{sec:program} and \lem{lem:scale}, and all
parameter and state bounds of \thm{thm:upper} hold. First note two identities
valid independently of any refresh convention:
\begin{equation}\label{eq:lag}
   E_{t+1}=\beta_t-\rho(\beta_t-E_t)=\min(\beta_t,E_t),
   \qquad H_{t+1}=\rho(1-S_t).
\end{equation}
Thus \(E_t\) is the minimum of \(1\) and all \(\beta_q\) for \(q<t\).
When a halving takes effect \(E\) may still exceed the new step size.
With \(0\le\beta,E\le1\) we have \(0\le G'\le\beta\) and \(F'\le1\).
With \(0\le S\le2\) we have \(H'\in[0,1]\).

At frame \(t\) attach to slot \(u_i\) the logical coordinate
\begin{equation}\label{eq:phase}
                      1+((t+i-1)\bmod k).
\end{equation}
When the array rotates left, each entry keeps its logical label. In the
absence of pending pulses and unless releasing, \(u_1(t+1)=u_\star(t)\).
The label of that head at \(t+1\) is also the label of the tail \(u_k\)
at \(t+2\). Thus for a move or rescaling of logical coordinate \(i\) we
issue at \(t\) satisfying \(1+((t+1)\bmod k)=i\). A release uses
\(t\equiv0\pmod k\). For \(k=1\) both rules impose no wait.

The initial three idle frames leave \(S,\beta,Y\) unchanged, refresh
\(H,E\), and rotate a zero array. Assume now that an instruction is
issued at \(t\) with no pulse pending. The logical data agree with the
stage program, \(E,H\) have refreshed, and \(Y\) contains the last
released vector, initially zero. On any row with inactive indicator,
the corresponding pulse vanishes. Indeed, for the scalar gates the
offered quantities \(\beta,\beta/2,u_\star,u_\star/2,E-H\) are at most
one, and on the difference gates \(|u_i-Y_i|\le1\). In particular this
argument for an inactive ramp uses \(H\ge0\) even when a refresh is
pending. The active cases are as follows.

\begin{enumerate}[label=\textbf{\arabic*.}]
\item \emph{Move, symbols 1 and 2.}
At \(t+1\) the selected \(L_+\) or \(L_-\) equals \(\rho(E_t-H_t)\)
and the work array has rotated once. The stage schedule gives
\(E_t=\eps\) and \(H_t=\rho(c-X)\) at this issue. At \(t+2\) the tail
is the selected old head plus or minus the ramp. Equation~\eqref{eq:convex}
with the scale of \lem{lem:scale} puts this result in \([0,1]\), so
rectification leaves it intact.
\item \emph{Pointer, symbol 3.}
The value \(C(t+1)=\beta_t\) is subtracted from \(S\) at \(t+2\).
The new cumulative mass is at most one, so \(S\ge X\ge0\), including
the last subtraction at \(X=0\). At \(t+3\) the new \(H\) is correct.
\item \emph{Step size, symbols 4 and 5.}
At \(t+1\), \(B_-\) is \(\beta_t/2\) or \(B_+\) is \(\beta_t\).
At \(t+2\) this halves or doubles \(\beta\). Preparation, restoration
and \eqref{eq:trial} keep the result in \([0,1]\). At \(t+3\),
\eqref{eq:lag} has incorporated the new value exactly once as a minimum.
\item \emph{Rescaling, symbols 6 and 7.}
The pulse at \(t+1\) holds \(u_\star(t)/2\) or \(u_\star(t)\).
The phase rule makes the result at \(t+2\) half or twice the intended
coordinate, within \([0,1]\) by \lem{lem:scale}. For \(k=1\) the same
slot stays at the head, and only one update uses the pulse.
\item \emph{Release, symbol 8.}
The phase puts every logical coordinate in its original slot. All
earlier pulses are zero. The subtraction of one clears the whole work
array at \(t+1\), and \(S=X\) becomes \(1+X\). The difference rows
read the vector \emph{before} it is cleared, while \(Y(t+1)=Y(t)\).
At \(t+2\) each coordinate is
\[
 \rho\big(Y_i(t)+\rho(u_i(t)-Y_i(t))-\rho(Y_i(t)-u_i(t))\big)
     =u_i(t).
\]
This is exactly the whole vector \(g_j(X)\), and \(H\) has refreshed.
\end{enumerate}

In every case the selected pulse is at most one, and it is zeroed by the
next idle symbol. The range checks above apply immediately to the next
inactive gates. Every required data change has taken effect by \(t+2\),
and all refreshes are complete by \(t+3\). Additional idle frames preserve
the logical values. The next nonzero symbol occurs no earlier than \(t+4\),
which closes the induction. This proves the timing in
Table~\ref{tab:instructions} and Figure~\ref{fig:clock}.

The decoder uses \(17\) entries of magnitude at most \(16\), the scalar
group uses \(12\) of magnitude at most \(2\), and the other \(4k\) lie in
\([0,1]\). Expanding the affine abbreviations, the largest absolute
coefficient is \(17^2=289\), from \eqref{eq:decode}. This is an entrywise
bound on the parameters, with no assertion about the operator norm.

\paragraph{Two traces of the clock.}
Use the quadratic schedule at $j=1$ with all mass at $\mathbf1$.
For $k=1$ the nonzero symbols starting at frame 3, four frames apart,
are
\[
 4,\ 4,\ 5,\ 1,\ 3,\ 3,\ 2,\ 6,\ 4,\ 5,\ 4,\ 7,\ 7,\ 8 .
\]
At $X=7/8$ the outward ramp is one and the return ramp is $1/2$.
The visible value is zero at frame 56 and $1/4$ at 57.
For $k=2$ take the first-coordinate step first. The outward moves
issue at 19 and 24, and the four leaf advances at 28, 32, 36 and 40.
The remaining moves issue at 45, 49, 54 and 59, in directions
$-e_1,e_1,-e_2,-e_1$. Work halvings issue at 63 and 68, the
step halving at 72, and the zero root scan at 76, 80, 84 and 88.
After doublings at 93, 97, 101 and 106, 110, 114, the aligned
release issues at 118. At $X=15/16$ the return group has weight
$1/2$, so the output changes from zero at 119 to $(1/4,1/4)$ at 120.

\subsection{Strict bias sharing}\label{app:strict}
This subsection completes the proof of \lem{lem:machine} by enforcing
\(a=b\) at width \(4k+31\) without altering any original coordinate or adding
iterations, and records the corresponding initialization for the uniform source
on \([-1,1]^d\). Adjoin two coordinates \(K,r_0\) with zero input and update
rows and shared biases \(1,P_0\), so that they remain constant at those values.
Give every original row its initialization bias \(a_i\) in both places; on every
row other than \(P\), place the fixed rational compensation \(b_i-a_i\) in
column \(K\) of the update matrix. For \(P\), define the update row by
\[
                         P'=\rho(R-r_0+P_0),
\]
where the last term is the shared bias itself. The two target-dependent
terms cancel on every update. In particular the matrix entry in
column $r_0$ is $-1$, independent of the target. In any other old row
the combined constant is $(b_i-a_i)K+a_i=b_i$. At initialization no
compensation is applied because the matrix acts only at updates. The threshold rows still use the affine
expression \(R\) from \eqref{eq:indicator}. Thus the original coordinates
agree frame by frame, and the width increases by precisely two.
The added coefficients have magnitude at most \(16\). When using the first
coordinate of the uniform source on \([-1,1]^d\), initialize \(S\) with
input coefficient \(1/2\) and bias \(3/2\), and use compensation \(-3/2\)
on \(K\) in this row. This finishes the proof of \lem{lem:machine}.

\subsection{Explicit constants for both schedules}\label{app:time}
Finally, we derive the explicit frame-count constants used in the completion of
\thm{thm:upper} (\app{sec:execute}) and verify the corresponding constants for
the preselected-\(p\) alternative \eqref{eq:fixed} in \app{app:simple}. For
the simultaneous schedule with \(N=2^{kj}\), we have \(j\le N\), \(j^2\le2N\),
and \(\sum_{s=0}^j n_s\le2N\) (for the second bound, check \(j=1,2,3\) directly
and note \(((j+1)/j)^2<2\) for \(j\ge3\)). Substituting into \eqref{eq:cost}
gives
\begin{align*}
 Q_j
 &\le k+(k^2+k+2)j+(k+2)j^2+N+3(k+3)N+4N\\
 &\le (k^2+7k+20)N\le (k^2+7k+21)N .
\end{align*}
The last bound leaves \(N\) instructions of slack. Both bounds include
the normalization at the root and the digit scans. The possible extra idle time before each instruction is bounded
by \(k-1\) from \eqref{eq:phase}.

Turning to the preselected-\(p\) schedule \eqref{eq:fixed}, the constant ratio
\(a_{s-1}/a_s=2^r\) yields \(M_Q<2^{k+r}\), while the largest trial step still
satisfies \(2^{k-1}a_{s-1}\le1/2\). In \eqref{eq:mass}, the leaf contribution
remains at most one in units of \((kh)^p\), and the coarse-level terms sum to
\(\sum_{s\ge1}2^p2^{(p-k-r)(s-1)}\). The same-source coupling in
\eqref{eq:transition} still changes at most $2N$ intervals of length
$\eps$ each. With the new width it gives
\[
 W_p^p(\law{g_j},\widehat\nu_j)\le 2k^pN\eps
 =2k^p2^{-rj}\le 2(kh)^p
\]
because $r\ge p$. Taking roots and adding the two errors gives
\[
           A=1+\frac{2^p}{1-2^{p-k-r}},\qquad
           F=k\big(A^{1/p}+2^{1/p}\big).
\]
Prepare the width by \(k+r\) halvings and \(rj\) doublings. At each
change of level use \(r\) step halvings and \(k\) work halvings.
The nonleaf digit total is at most \((k+r)N\). Include all \(k(k+r)j\)
final doublings. The revised bound is
\begin{align*}
 Q_j
 &\le (k+r+rj)+(rj+kj)+N+3(k+r)N+4N+k(k+r)j+1\\
 &\le (k^2+kr+5k+6r+6)N .
\end{align*}
With \(D^*=k^2+kr+5k+6r+6\), use
\(B^*=3+(k+3)D^*/(1-2^{-k})\) in \eqref{eq:clock} and
\(2(B^*)^{1/k}\max\{k,F\}\) in \eqref{eq:upper}. The proofs of
\eqref{eq:convex} and the physical induction require only that the
thresholds be ordered multiples of \(\eps\), the specified scale changes
be made, and the pointer and work bounds hold. All of these conditions
have been checked for the revised schedule.

\paragraph{Finite checks of the layer.}
The supplementary programs in \texttt{checks/} compare logical operations with integer evaluations of the row equations. On the quadratic and simpler linear precision schedules, 19 test programs cover repeated thresholds, atoms on grid boundaries and releases with an instruction pending at truncation. All five deliberately injected errors were detected, including an incorrect rotation phase and replacing upward dyadic rounding by a floor. For the two fixed-order schedules, eight additional programs in dimensions one through three compare each visible output to rounded chords or to a ramp sum formed from positive-mass visits alone. All 1,105 seed--release pairs agreed in exact arithmetic. For Corollary~\ref{cor:envelope}, an additional check uses a sequence
with analytically known tail minima, zero precision increments and
large jumps. It compares both implementations and checks the slope
of the held map across dips. These finite regression tests complement
the induction above.

\section{Prior results and alternative constructions}\label{app:compare}\label{sec:related}
Table~\ref{tab:comparisons} separates the deductions for untied networks,
equal weights and abstract codes from the wider recurrent constructions
in Appendices~\ref{app:compiler} and~\ref{app:alttransport}.
Theorems~\ref{thm:upper} and~\ref{thm:lower} are proved independently.

\begin{table}[htbp]
\centering\small
\caption{Approximation guarantees and their assumptions. The mass and
sparse interpolation programs both attain \eqref{eq:intro} for all
finite orders.}
\label{tab:comparisons}
\begin{tabularx}{\linewidth}{@{}L{.24\linewidth}ZZ@{}}
\toprule
Setting & Available guarantee & Remaining issue for a recurrence\\
\midrule
Untied layers \citep{yang,huang} &
One network per resolution can serve every finite order. &
The all-time extension uses fresh exact masses in successive layers.\\[4pt]
Abstract codebooks \citep{li,gao} &
One \(O(N)\)-bit index gives \(O_{k,p}(N^{-1/k})\) accuracy for every finite \(p\). &
No fixed-register decoder is supplied that runs in \(O_k(N)\) steps.\\[4pt]
Equal masses \citep{li} &
\(N\) points suffice at rate \(N^{-1/k}\) through order \(k\). &
Above order \(k\), rounding even a single mass can cost order \(N^{-1/p}\).\\[4pt]
Hilbert quantile and sparse interpolation &
One program on a wider general register layer serves all finite orders at every time. &
The rate alone gives neither the minimum input slope at a chosen order nor a law lower bound.\\
\bottomrule
\end{tabularx}
\end{table}

\paragraph{Lower bounds for laws and for slopes.}
The proof in \app{sec:lower} combines a packing on separated grid points
\citep{berger,private}, random subgraph separation \citep{pollard}
and a polynomial sign bound \citep{gj}. For related capacity bounds on
recurrent networks see \citet{ks}. Taking the union of the polynomial
lists makes the logarithm of the test count additive with the time term.
For the endpoint, \citet{tanielian} use preservation of connected support
under continuous maps. \citet{steph} quantify the Lipschitz--$W_1$
trade-off for empirical targets, and \citet{salmona} study multimodal
pushforwards of a Gaussian source. Appendix~\ref{sec:limits} relates the
crossing estimate to iteration count and combines it with the volume
bound for a curve.

\subsection{One feedforward network at a chosen resolution}\label{app:untied}
\citet{yang} relate feedforward capacity to discrete approximation.
Their piecewise linear representation lemma and the finite-support
lemma of \citet{huang} each give the finite-order rate at a chosen
resolution. In the latter argument one must interpolate the error
relative to the discrete target.
Let \(h=2^{-j}\) and \(N=h^{-k}\). Pushing the exact mass of each leaf directly
to its lower corner defines a discrete law \(\gamma_j\) supported on at most
\(N\) points, and the same-cell coupling yields \(W_\infty(\nu,\gamma_j)\le kh\).
For a scalar absolutely continuous source, \citet[Lemma~10]{huang} give an arbitrarily accurate feedforward
approximation in \(W_1\) to any discrete law with support size at most
\[
    \frac{w-k-1}{2}
      \left\lfloor\frac{w-k-1}{6k}\right\rfloor
      \left\lfloor\frac{L}{2}\right\rfloor+2
\]
when \(w\ge7k+1,\ L\ge2\) are the width and depth in that lemma.
The range can be kept in a convex set containing the support.
Take \(w=7k+1,\ L=2N\), giving capacity \(3kN+2\), and choose the
cube for that convex set. Use the scalar uniform source \(\unif\)
in what follows. Request Euclidean \(W_1\) error less than
\(2^{-j^2}/\sqrt{k}\) to ensure \(\ell_1\) error below \(2^{-j^2}\).

For the resulting \emph{one} network \(g\), the bound
\(d^p\le k^{p-1}d\) for \(0\le d\le k\) gives
\begin{align*}
 W_p(\law{g},\nu)
   &\le W_p(\law{g},\gamma_j)+kh\\
   &\le k^{1-1/p}2^{-j^2/p}+kh
    \le \big(k+k^{1-1/p}2^{p/4}\big)h .
\end{align*}
The last step uses \(j-j^2/p\le p/4\). Only the small error to the
\emph{discrete} law is interpolated. Interpolating a total \(W_1\)
bound of order \(h\) would yield just \(h^{1/p}\).

There is also a direct route via \citet[Lemma~3.1]{yang}. Partition the interval by the positive masses
\(w_i\) of the atoms. At the end of each nonfinal interval, replace the
constant map by a straight transition to the next atom over length
\(\min(w_i/2,2^{-j^2}/N)\). After constant extension on both sides there
are at most \(2N-2\) breakpoints, including the two outer knots.
The lemma allows \(6kN\) interior knots in addition to the two outer ones
at this width and depth. Redundant knots may be inserted. A single atom needs just a constant.
Coupling on the source interval gives a discrepancy set of length at
most \(2^{-j^2}\), irrespective of intersections among the images of
the segments. Both arguments allow new parameters at every resolution.

For $W_1$, \citet[Theorem~6]{peb} and \citet[Corollary~8]{riegler}
give constructions with quantized or rational parameters. For an
integer $K\ge2$, the latter obtains $W_1\le3/K$ and slope at most
$2^{k+1}K^k$ in the maximum norm (Eqs.~450 and~456). Both bounds
increase by at most a factor of $k$ in $\ell_1$. At the same resolution
$h=1/K$, \prop{prop:lip} gives slope $O_k(h^{-\max\{1,k-1\}})$ and
a matching worst-case lower bound.

\subsection{An infinite sequence of untied layers}\label{app:infinite}
With untied layers one can retain bounded weights and states at every
depth by encoding fresh exact cumulative masses in successive biases.
For each \(j\) enumerate the positive-mass corners of \(\gamma_j\) as
\(v_1,\ldots,v_l\) and let \(c_i\) be the cumulative mass through \(v_i\). Use
\(2k+2\) nonnegative coordinates holding \(X\), a retained output \(Y\), a work
vector \(w\), and one temporary scalar. Setting \(\delta=2^{-kj-j^2}\),
initialize \(w=\delta v_1\) in one layer.
For \(i=1,\ldots,l-1\), spend three layers first writing
\(\rho(c_i-X)\) in the temporary slot, then replacing it by
\(L_i=\rho(\delta-\rho(c_i-X))\), and finally updating
\[
                   w\longleftarrow \rho\big(w+(v_{i+1}-v_i)L_i\big).
\]
The thresholds and displacements can be written directly in the separate
layers. The other slots are copied whenever needed. The coefficients
\(L_i/\delta\) are nonincreasing with \(i\). As in \eqref{eq:convex},
each work prefix divided by \(\delta\) is a convex combination, now
starting at \(v_1\). No clipping changes the intended sum. The intervals
of change may overlap, but their union still has length at most
\(N\delta=2^{-j^2}\). Doubling the vector \(kj+j^2\) times and copying
it into \(Y\) in one layer completes the stage.

All slots stay in \([0,1]\), all coefficients have magnitude at most
two, and the readout always selects \(Y\). The stage consumes
\(2+3(l-1)+kj+j^2=O_k(N)\) layers. Couple to the exact staircase on the source interval. Off the transition
intervals all its steps agree with the ramp sum, and on their union the
distance is at most \(k\). This discrepancy estimate
and the geometric sum in \eqref{eq:clock} give the all-time finite-order
rate, with the initial output zero. This comparison spends an unlimited
sequence of real layer parameters, including exact cumulative masses.
It explains why a description of the schedule for a finite shared map
is a separate part of the problem.

\subsection{Equal weights at the critical order}\label{app:equal}
Deterministic equal-weight approximations can be obtained by measure
decomposition and successive rounding \citep{chevallier,seeger}.
Multiscale transport estimates also occur in empirical measure bounds
\citep{fournier,weed}. \citet[Lemma A.1]{metric} pass residual mass
along a grid path at fixed precision. In \app{sec:mass} each unassigned
submeasure passes to its parent, with the negative binary logarithm of
the mass unit increasing quadratically in the level.

At $p=k$, a logarithm-free equal-weight bound follows from
Hilbert-ordered resampling. Given an integer $N\ge1$, snap $\nu$ to the
centers of a grid with $\lceil N^{1/k}\rceil$ cells per axis. Every center
is interior and the displacement is $O_k(N^{-1/k})$.
\citet[Theorem~4]{li} prove that Hilbert-ordered
stratified resampling of a finite weighted cloud into \(N\) equal
weights gives, for a fixed \(p\), almost surely a Euclidean Wasserstein
error at most \(2\sqrt{k+3}\,N^{-1/\max(p,k)}\).
Take one successful realization at \(p=k\). Convert to \(\ell_1\)
by a factor at most \(\sqrt k\) and add the grid error.
The resulting equal-weight law \(\eta_N\) satisfies
\(W_k(\nu,\eta_N)=O_k(N^{-1/k})\). Monotonicity covers every \(p\le k\),
and for \(p>k\),
\[
      W_p^p(\nu,\eta_N)\le k^{p-k} W_k^k(\nu,\eta_N)=O_{k,p}(N^{-1}).
\]
This uses a single realization and avoids intersecting uncountably many
probability-one events. In particular a logarithmic penalty at \(p=k\)
is unnecessary. For \(p>k\), \prop{prop:equal} explains the worst-case
loss within this class.

\subsection{One abstract codebook for every finite order}\label{app:entropy}
A Hilbert curve and the metric entropy of monotone functions
\citep{li,gao} yield a single $O(N)$-bit index for all finite orders.
The argument controls the length of the description without giving a
bounded-register continuous decoder that runs in $O_k(N)$ updates.
Take a surjective \(1/k\)-H\"older Hilbert curve
\(H:[0,1]\to\cube\) as in \citep[p.~8 of the preprint]{li}, with constant \(K_k\)
in \(\ell_1\) (and the identity when \(k=1\)). The function
\(s(y)=\min H^{-1}(\{y\})\) is a Borel right inverse, since
\(\{y:s(y)\le a\}=H([0,a])\) is compact for \(0\le a\le1\).
For the quantile function \(Q\) of \(s_\#\nu\), the law of \(H(Q(X))\)
is \(\nu\), also in the presence of atoms.

For each integer \(i\ge1\), \citet[Theorem~1.1, one-dimensional domain]{gao} give an \(L^i\)
covering of the monotone functions with values in \([0,1]\) whose
logarithmic size is \(O_i(\eta^{-1})\) at radius \(\eta\).
Reflection of the argument interchanges the two directions of monotonicity.
Use Borel versions of the centers and clip them to \([0,1]\)
if necessary. Changes on null sets leave all the estimates unchanged. A center \(Q'\) gives, by the
same input and Jensen's inequality,
\[
  W_i^i(\nu,\law{H\circ Q'})
       \le K_k^i\,\mathbb E|Q(X)-Q'(X)|^{i/k}
       \le K_k^i\big(\mathbb E|Q(X)-Q'(X)|^i\big)^{1/k}.
\]
Thus \(\eta=(\delta/K_k)^k\) gives a \(W_i\) cover of the cube laws
with base-two log size at most \(A_i\delta^{-k}\) for \(0<\delta<k\).
Here \(A_i\ge1\) may depend on \(k\), and may be enlarged to cover
larger radii.

Set \(h=N^{-1/k}\) and \(\delta_i=(2^iA_i)^{1/k}h\).
Only finitely many \(i\) have \(\delta_i<k\). For these indices take
the indicated covers, and choose a representative from every nonempty
intersection of one ball from each cover. If there are no active indices,
take one arbitrary representative. The logarithm in bits of the number
of representatives is bounded by
\[
          \sum_{\delta_i<k} A_i\delta_i^{-k}
                  \le N\sum_{i\ge1}2^{-i}=N .
\]
For each \(\nu\), choose one intersection containing it. The same
representative works at every finite \(p\). With \(i=\lceil p\rceil\),
its \(W_p\) error is at most \(2\delta_i\) for an active \(i\) and at
most \(k\le\delta_i\) otherwise. This argument specifies index length.
Even the representatives themselves may be complicated probability laws,
and the covering argument supplies no sequential decoder of a given cost.

\subsection{Transferring a uniform function estimate}\label{app:modulus}
\citet{zhang} study approximation by composing a fixed-size ReLU block.
\citet{hab} and \citet[Thms.~3.1 and 5.4, Lemmas~B.18 and B.20]{ahb}
study the choice of a recurrent program before the budget is specified.
The latter encode a program in a real number and retain completed
iterates. Their simulation assumes a uniformly bounded machine trajectory
over inputs and times for the chosen tape. Their Theorem~3.4 gives a
lower bound for compact function classes under a parameter bound and an
entropy hypothesis. In another formulation, \citet[Eq.~(8) and
Theorem~3.3]{tian} use a loop to approximate a log-density potential
(negative energy) and define the law by normalizing its exponential.

If \(f_\#\unif=\nu\), then the common-input coupling bounds the law error
of \(y_t\) by the \(L^p(\unif)\) norm of \(\norm{y_t-f}_1\), including
\(p=\infty\). Conversely functions far apart can generate the same law,
as \(x\) and \(1-x\) demonstrate. A function approximation lower bound
alone therefore gives no distribution lower bound.
The Hilbert quantile transport can have jumps. Even allowing an
approximate transport, a single-scale uniform estimate faces a
restriction for the two-vertex law. Appendix~\ref{app:alttransport}
gives the complementary argument using integrated error, first for a
fixed order via the Besov class $B^{1/k}_{k,\infty}$ and then for
all finite orders using a single sparse interpolation program.

Consider the particular type of uniform estimate on \([0,1]\)
\begin{equation}\label{eq:modulus}
 \sup_x\norm{y_t(x)-f(x)}_\infty
  \le C\big(Mu+\omega_f(u)\big),\qquad
  u=(1+t)^{-1},\qquad M=\max\{1,\sup_x\norm{f(x)}_\infty\},
\end{equation}
where \(\omega_f(u)=\sup_{|x-x'|\le u}\norm{f(x)-f(x')}_\infty\).
Whenever such an estimate is available, an exact cube-valued transport
with a common \(1/k\)-H\"older bound gives the desired order even for
\(W_\infty\), after multiplying by \(k\). This statement is conditional
on the function estimate. We do not require a function approximation
theorem for the proof of \thm{thm:upper}.

Take any continuous $f$ and write $u=(1+t)^{-1}$. A direct
common-input coupling followed by \eqref{eq:modulus}, with fixed $C>0$,
would give
\[
 W_k(\law{y_t},\pair)\le W_k(\law{f},\pair)+kC(Mu+\omega_f(u)).
\]
The factor $k$ converts maximum coordinate error to $\ell_1$ cost.
We can quantify exactly what this argument loses even if the comparison
map changes with the budget. For the equal mixture $\nu_{\pm}$ of opposite
vertices, define
\[
 D_k(u)=\inf_{f\in C([0,1],\mathbb R^k)}
 \max\{ W_k(f_{\#}\mu_*,\nu_{\pm}),\,\omega_f(u)\}.
\]
For $0<u\le 1$,
\[
 \tfrac18 u^{1/(k+1)}\ \le\ D_k(u)\ \le\ k u^{1/(k+1)} .
\]
Indeed, put $w=\omega_f(u)$ and $d=W_k(f_{\#}\mu_*,\nu_{\pm})$.
If $d\ge 1/8$ or $w\ge1/4$ the lower bound follows immediately.
Otherwise $W_1\le d<1/8$, so the crossing interval of
\app{sec:cross} has length $\ell>0$.
On that interval the first coordinate changes by $1/2$, hence
$1/2\le w\lceil\ell/u\rceil$ and $\ell w\ge u/4$.
On this interval the first coordinate alone costs at least $1/4$
against either vertex, giving $d^k\ge\ell/4^k$ as in \eqref{eq:cross}.
Thus $d^k w\ge \ell w/4^k\ge u/4^{k+1}$, as needed.

Conversely, take $L=u^{k/(k+1)}$ and let $f$ move linearly from
$\mathbf 0$ to $\mathbf 1$ on the interval of length $L$ centered at
$1/2$, staying at the corresponding endpoints elsewhere. Then
$\omega_f(u)\le u/L$ in the maximum norm. Sending the left and right
halves of the source to the corresponding vertices costs at most
$k L^{1/k}$ in $W_k$, since only the bridge contributes.

For clarity, the best right-hand side of the coupling bound itself obeys
\[
 \min\{1,kC\}D_k(u)
 \le \inf_f\{W_k(\law{f},\pair)+kC(Mu+\omega_f(u))\}
 \le k(1+2C)u^{1/(k+1)} .
\]
The infimum ranges over the same continuous maps, and the bridge has
$M=1$. This optimizes a numerical upper bound only. Attaining the
function estimate with a given network is a separate question.
Consequently a certificate that separately bounds both terms by $O(u^{1/k})$
cannot succeed on this target. This limitation concerns the stated
single-scale estimate. Integrated estimates or a different algorithm
remain possible.

\subsection{A wider register layer for the mass algorithm}\label{app:compiler}
We implement \app{sec:program} with general register operations at
width \(89+5k\) and state bound \(256\). This gives the scheduling
requirements independently of the width calculation in \app{app:rows}.

Use a cyclic array \(X_1,\ldots,X_{L_0}\) of length \(L_0=66+2k\),
initially \(1+X,1\) followed by \(32+k\) zero pairs. We retain a
general register bank of 32 pairs for comparison. For the mass algorithm six hold
scalars and 26 remain zero. In \app{app:alttransport} the alternative
program uses twelve scalar pairs. In both programs the last \(k\) additional pairs store work
coordinates. The width comparison concerns these particular
implementations and gives no lower bound for general simulators.
For a second
instruction stream \(\sigma_t\in\{0,\ldots,6\}\), start with an idle
symbol and leave two idle symbols after every nonzero one. Issue each
instruction at its earliest legal phase after these waits.
Set \(\Lambda=16\) in a constant coordinate. Use a program register
\(P=\Lambda\sum_{j\ge0}2\sigma_{t+j}16^{-j-1}\) and seven pairs
\[
 A_i=\rho(16P-(2i-1)\Lambda),\qquad B_i=\rho(16P-2i\Lambda)
       \quad(1\le i\le7).
\]
The pairs start at zero. Define \(J_i=A_i-B_i\), \(J_8=0\),
\(I_i=J_i-J_{i+1}\), and \(P_*=16P-2\sum_i J_i\).
By the calculation in \app{app:decoder}, \(I_i=\Lambda\ind_{\{\sigma_t=i\}}\).
Update \(P'=\rho(P_*)\), \(\Lambda'=\Lambda\), and update the pairs by
substituting the old affine expression \(P_*\) for \(P\) in their formulas.
There are \(16\) decoder coordinates. The seventh action is unused.
Here \(P\) is the sole target-dependent initial entry, and the scale row starts at \(16\). All these coordinates are bounded by \(16\Lambda=256\).

Let \(\mathcal G_i(v)=\rho(v-4(\Lambda-I_i))\). Use a nonnegative
accumulator \(B\) and six pulses, all initially zero, with rows
\begin{align*}
  g_+'&=\mathcal G_1(X_1), &g_-'&=\mathcal G_2(X_1),
     &g_h'&=\mathcal G_3(B/2),\\
  g_c'&=\mathcal G_4(B),   &g_n'&=\mathcal G_5(B),
     &g_o'&=\mathcal G_5(X_2).
\end{align*}
The other data rows are
\[
 B'=\rho(B+g_+-g_--g_h-g_c),\qquad
 X_i'=\rho(X_{i+1})\ (i<L_0),\qquad X_{L_0}'=\rho(X_1+g_n-g_o).
\]
Symbols \(1,2,3,4\) add the head to \(B\), subtract it with clipping,
halve \(B\), or clear it, respectively. Symbol \(5\) writes \(B\)
to the slot second at issue time. Indeed two frames later the tail is
\(\rho(X_2+B-X_2)=B\) in terms of the issue values. Each operation
finishes after two steps. In zero-based logical addresses, physical
slot $i$ at frame $t$ carries address $(t+i-1)\bmod L_0$, since a
write replaces the value traveling from the head to the tail.
To read address $r$ issue at $t\equiv r\pmod{L_0}$, and to write
it issue at $t\equiv r-1\pmod{L_0}$. In either case take the first
such frame after the required waits. The first
following idle applies the pulses and clears them in parallel.
The second leaves no pending update. Alignment
adds at most $L_0-1$ frames.

For this algorithm it suffices to use pairs \((v,0)\) for nonnegative
data. Reserve pairs for \(S,\beta,E,H,L\), a temporary value and the
\(k\) work coordinates. To load a value, clear \(B\) and add its slot.
Store by symbol \(5\). Thus one can copy \(1+X\) and \(1\) to initialize
or reset registers, halve a loaded value, double by adding its original
slot again, and form any required clipped difference. After the initial setup and after every step-size operation, update the running minimum to include the current step size. For the minimum
store \(d=\rho(E-\beta)\) temporarily and set \(E\leftarrow E-d\).
Use \(H=\rho(1-S)\), \(L=\rho(E-H)\) at an edge, then update the
specified work slot. The two original array entries are preserved throughout. In particular,
initialize \(\beta=E=1\) once and carry both across releases. Only the
pointer and work registers need resetting between stages. To add or subtract
\(L\), load the work value, apply symbol \(1\) or \(2\) at the slot for
\(L\), then write back. The stage bounds proved in \app{sec:program}
give values at most two, including each of these arithmetic intermediates.
Clearing a work slot writes a cleared accumulator. This implements each
logical arithmetic operation in a bounded number of accesses, hence
\(O_k(1)\) frames including alignment.

Finally use \(3k\) coordinates \((N_i,O_i,S_i)\) initially \((0,0,16)\).
Put the work pairs at positions \(p_i=65+2i,p_i+1\), \(1\le i\le k\).
Issue symbol \(6\) only at \(t\equiv0\pmod{L_0}\) and with no pending
pulses. Use
\begin{align*}
 N_i'&=\mathcal G_6(\Lambda+X_{p_i}-X_{p_i+1}),&
 O_i'&=\mathcal G_6(S_i),\\
 S_i'&=\rho(S_i+N_i-O_i),&
 y_i&=S_i-\Lambda .
\end{align*}
At any phase every offered value is at most \(2\Lambda\), so the
unselected penalty \(4\Lambda\) always suffices. At the release phase
each pair holds \((w_i,0)\). At the next frame $N_i=\Lambda+w_i$ and $O_i$ equals the
old $S_i$, while the visible vector is still the old output.
Two frames after issue all outputs therefore equal $w_i$ together. They persist while the work slots
are cleared and the pointer is reset. The total width is
\((66+2k)+7+16+3k=89+5k\), with a single target-dependent initialization
bias. Each stage has \(O_k(N)\) instructions including the reset and snapshot,
each costing \(O_k(1)\) frames. The next effective release is thus at
most \(O_k(2^{k(j+1)})\) frames from initialization while \(g_j\) is
visible. The same holding argument as in \eqref{eq:clock} applies.

\subsection{A transport construction with the same simultaneous rate}
\label{app:alttransport}

We obtain the same all-time rate by approximating a transport on
the wider layer of \app{app:compiler}.

\paragraph{The fixed-order reduction.}
With the Hilbert curve and quantile of \app{app:entropy}, let
\(F=H\circ Q\), so \(F(X)\sim\nu\). Choose a monotone version of \(Q\)
on the closed interval. Any nondecreasing $Q$ with this pushforward
property works, including a quantile of a chosen lift of $\nu$
to the curve parameter. For \(0<u<1\),
\[
 \int_0^{1-u}\!\norm{F(x+u)-F(x)}_1^k\,dx
 \le K_k^k\!\int_0^{1-u}\!(Q(x+u)-Q(x))\,dx\le K_k^k u.
\]
Thus each coordinate belongs to a fixed-radius Besov ball
\(B^{1/k}_{k,\infty}([0,1])\), using first differences when \(k>1\)
and the sum of two first-difference bounds for the second difference
when \(k=1\). The strict embedding margin for \(L^p\) is
\(1/k-(1/k-1/p)_+=\min(1/k,1/p)>0\) at each finite order.
Any all-time \(L^p\) approximation guarantee of order
\((1+t)^{-1/k}\) on this ball gives the corresponding generation
bound by coupling through \(X\). A program selected for that loss
may depend on \(p\). The converse comparison fails even on an interval. Indeed,
\(X\) and \(1-X\) have the same law and mean absolute difference \(1/2\).

\paragraph{One program for all finite orders.}
We now prove the simultaneous upper rate directly, with width \(89+5k\)
and state bound \(256\). Write \(I_\ell F\) for linear interpolation at
the nodes of mesh \(2^{-\ell}\), \(D_0=I_0F\) and
\(D_\ell=I_\ell F-I_{\ell-1}F\) for \(\ell\ge1\).
Each new midpoint \(z\) of a parent interval \([a,b]\) contributes
the hat \(\psi_z(x)=(1-2^\ell|x-z|)_+\) times
\(c_z=F(z)-(F(a)+F(b))/2\).
The hats have disjoint interiors at each positive level. Since
\(\norm{c_z}_1^k\le K_k^k(Q(b)-Q(a))\), their coefficient powers
sum to at most \(K_k^k\) per level. Level zero uses the endpoint hats $1-x$ and $x$
with coefficients \(F(0),F(1)\). Also \(I_\ell F\to F\) almost
everywhere, since \(Q\) has at most countably many discontinuities.

At stage \(J\ge1\) put \(N=2^J,\ a_J=\lceil J/k\rceil,\ E=2^{-a_J}\).
Use the following dyadic steps for every coordinate.
\[
 H_\ell=
 \begin{cases}
 E\,2^{-(J-\ell)},&0\le\ell\le J,\\
 E\,2^{\lfloor\sqrt j\rfloor},&\ell=J+j,\quad j\ge1 .
 \end{cases}
\]
For \(H_\ell<1\) replace each scalar coefficient \(c\) by
\(H_\ell n\), \(n=\operatorname{sgn}(c)\lfloor |c|/H_\ell\rfloor\).
Drop levels with \(H_\ell\ge1\), so only \(j<a_J^2\) is needed.
Write \(\widehat D_\ell\) for the resulting level, zero if dropped.
Starting at zero, add each level and clip each coordinate to \([0,1]\).
Clipping is nonexpansive and leaves the exact partial sum \(I_\ell F\)
unchanged. In detail, if $v_\ell$ denotes the clipped approximation
and $v_{-1}=I_{-1}F=0$, then coordinatewise
\[
 |v_\ell-I_\ell F|\le |v_{\ell-1}-I_{\ell-1}F|+
 |\widehat D_\ell-D_\ell|.
\]
Continue with zero increments at discarded levels. Thus the final error in each coordinate is bounded almost
everywhere by the sum of the absolute level errors, including the
discarded tail.

For \(\ell\le J\) the sum of the uniform errors is at most \(2E\).
At \(\ell=J+j\) the coefficient error is at most
\(\min(H_\ell,|c|)\), even on discarded levels. For \(p\ge k\),
writing $c_{z,i}$ for coordinate $i$ of \(c_z\), we have
\[
 \norm{(D_\ell-\widehat D_\ell)_i}_{L^p}^p
 \le 2^{1-\ell} H_\ell^{p-k}\sum_z |c_{z,i}|^k
 \le C_k E^p\,2^{-j+(p-k)\lfloor\sqrt j\rfloor}.
\]
Here \(2^{-J}\le 2^k E^k\). Taking roots and summing gives
\(O_{k,p}(E)\) for every fixed finite \(p\ge k\), and monotonicity
covers smaller orders. Coupling each output with \(F(X)\) and summing
over coordinates proves the stage bound.

\paragraph{Linear work.}
Encode the retained grid indices at level \(\ell\) with \(\ell+1\)
bits, including the right endpoint. Visit their common prefixes in
depth-first order. If \(M>0\) indices survive among \(V=2^\ell+1\),
the tree has \(O(M(1+\log(V/M)))\) vertices by summing
\(\min(2^b,M)\) over depths \(b\). Charge also
\(\sum_{n\ne0}(1+\log_2 |n|)\) for integer multiples.
An empty level needs no traversal. We process the coordinates
successively, charging a factor $k$. On dense levels the full tree costs \(O(V)\). The mean of \(|c|\)
over all sites, inserting zeros, is \(O_k(V^{-1/k})\) by the power
sum. Concavity of \(\log(1+x)\) bounds the bit cost by
\(O_k(V(1+J-\ell))\), summable to \(O_k(N)\).
On fine levels both \(M\) and the bit cost are bounded by
\(C_k\sum |n|^k\le C'_k N 2^{-k\lfloor\sqrt j\rfloor}\).
Using this bound capped at \(V\) in the increasing function
\(m(1+\log(V/m))\) (natural logarithm) gives
\(O_k(N(1+j)2^{-k\lfloor\sqrt j\rfloor})\) vertices, again summable
to \(O_k(N)\). The per-level overhead
\(O(1+\ell+|\log_2 H_\ell|)\) over all visited levels is
\(O_k((1+J)^4)=O_k(N)\).

\paragraph{Bounded implementation.}
Only nonnegative slots of \app{app:compiler} are needed. Set
\(h=2^{-\ell}\), \(D=H_\ell<1\) and form \(DX\) from the preserved
\(1+X\) and \(1\) by subtraction and halving. Start a position at zero
and the step at \(2D\). Halve the step on descent and add it to the
position for a one bit. Undo the addition before doubling on ascent.
At depth $b$ with prefix integer $r$, the step and position are
\[
       \Delta_b=2D\,2^{-b},\qquad z'=r\Delta_b .
\]
Indeed, on descent by bit $a$ the new prefix is $2r+a$ and the
new position is $r\Delta_b+a\Delta_{b+1}$. On return subtract
$a\Delta_{b+1}$ before doubling the step. This restores the parent
even when only one child survives. The word encodes all return
directions offline. No stack of addresses occupies the array.
Since every retained address is at most $2^\ell$, its truncated
prefix position lies in $[0,D]$. At depth $\ell+1$ the position is
$Dz$ and the step is $Dh$ for the site $z$.
 Two clipped differences give
\(|DX-Dz|\), so a third gives \(A=(Dh-|DX-Dz|)_+=Dh\psi_z(X)\).
Since $|n|D\le|c|\le1$, we have $|n|A\le h$. Sum these
multiples separately by sign. Each total is at most $h$ by
disjointness, or by the endpoint partition of unity at level zero.
Doubling each total $\ell$ times restores its scale within $[0,1]$.

Use the following pairs in \app{app:compiler}, with zero second
entries. The accumulator $B$ and both preserved inputs are separate.
\begin{center}
\begin{tabular}{@{}clcl@{}}
\toprule
Pairs & Contents & Pairs & Contents\\
\midrule
1--3 & $DX$, position $z'$, step & 7--8 & $A$, current integer multiple of $A$\\
4--5 & $(DX-z')_+$, $(z'-DX)_+$ & 9--10 & positive and negative totals\\
6 & sum of the two differences & 11--12 & candidate component, excess over one\\
\bottomrule
\end{tabular}
\end{center}
The step supplies $Dh$ at a leaf, including either endpoint when
$\ell=0$. Start pair 8 at zero and scan the bits of $|n|$ from
most to least significant, doubling the stored value and adding
$A$ on a one. Every intermediate multiplier is at most $|n|$.
Initialize both totals to zero at each level, including empty
levels where the zero update leaves the current component unchanged.
After restoring their scale, store the rectified difference of the component plus the
positive total and the negative total in pair 11. Subtract pair 12,
computed as the excess of pair 11 over one, and write back to the
component. These scratch values and the accumulator are at most
two, so the inactive gates in \app{app:compiler} remain closed.

The $k$ designated work pairs retain the completed components while
the remaining ones are computed. Issue symbol 6 at the aligned phase
after all components finish. Its pulses copy the old work values,
and two frames after issue the entire output is visible. Then clear
the work slots by writing the cleared accumulator. Reinitialize the
position to zero and the step to $2D$ for each traversal, overwriting
all scratch values before use. The two input entries persist.
The itinerary, bits and signs are encoded offline.
Each operation costs $O_k(1)$ physical frames. With the earliest
legal issue times, stage $J$ uses at most $C_k2^J$ frames including
reset. Effective releases $\tau_J$ increase without bound since every
stage issues a release. While stage $J$ is visible,
$1+t\le\tau_{J+1}\le C'_k2^{J+1}$, giving
$O_{k,p}(2^{-J/k})=O_{k,p}((1+t)^{-1/k})$ error. Before $\tau_1$
use the cube diameter. Padding stages to a common multiple of $2^J$
is optional.

This construction recovers the simultaneous rate. The mass program
also gives the smaller sufficient widths and state bound of
\thm{thm:upper} and controls the visible slope through the mass units.
The converse for laws requires the separate argument in \app{sec:lower}.

\subsection{Executing the interpolation program frame by frame}\label{app:frameaudit}

\paragraph{A case where the clipping time changes the output.}
For $k=2$ take the planar Hilbert curve from $(0,0)$ to $(1,0)$
with the four successive contractions
\[
  (x,y)\longmapsto \tfrac12(y,x),\quad
  \tfrac12(x,1+y),\quad
  \tfrac12(1+x,1+y),\quad
  \tfrac12(2-y,1-x),
\]
respectively on the four quarters after rescaling the argument to $[0,1]$.
Let $Q$ take the successive values $1/1024,1/16,1/3,682/1024$,
changing just after $1/8,1/4,3/8$. The corresponding values of
$F=H\circ Q$ are
\[
 (0,1/32),\qquad (1/4,0),\qquad (0,1),\qquad (31/32,31/32).
\]
For example, $1/3$ has the repeating base-four digit $1$, so its
image is the fixed point of the second contraction.

At stage $J=3$ consider the second coordinate at $X=129/512$.
The steps on levels zero through six are $1/32,1/16,1/8,1/4$
and three copies of $1/2$. The endpoint chord gives $2191/8192$.
The level-one quantized midpoint coefficient $7/16$ brings the
sum to $3997/8192$. Level two adds $-127/256$, giving $-67/8192$
before projection. The stored value is therefore zero. The last
four levels add $1/128,1/64,1/32,1/16$, respectively. The released
value is $15/128$. Delaying projection until the end would give
$893/8192$. This difference occurs between grid points even on
the finest retained mesh.

\paragraph{What the finite checks compare.}
The supplementary program \texttt{checks/interpolation.py} compiles
the operations of \app{app:alttransport} into a single word per
example. The physical rows of \app{app:compiler} see only the
decoded indicators. A separate logical trace updates addressed
slots two frames after issue. We compare the entire cyclic array
after accounting for rotation, the accumulator, all pulses and
the visible output at every frame, including alignment waits.
A second calculation interpolates the quantized nodal differences
directly on each full grid and clips after each level. This calculation
uses no traversal. It supplies the expected component values and
the vector to hold until the next publication.

Data rows are evaluated as continuous piecewise affine functions
on $[0,1]$ with rational knots and values. For an affine combination
we merge the knot lists. For rectification we split every segment
that crosses zero, then remove collinear interior knots. The direct
calculation also splits segments at one. This checks the whole
seed interval for these finite programs. The decoder represents
its remaining base-16 fraction by a suffix of the word with zero
tail. Two additional first-stage replays check that representation
by direct integer evaluation of the decoder rows.

Eight programs in dimensions one and two cover 689,340 physical
updates, 170 component levels (59 empty), 416 tree returns and
23 simultaneous publications followed by resets. The checks
include both signs of clipping, access to all twelve scratch pairs,
preservation of unused slots and a separate integer evaluation of
the data rows at one seed per program. Nine deliberately faulty
variants were detected. These tests exercise finite prefixes.
The general error and time bounds follow from the arguments above.

\end{document}